%% file: acl_latex.tex
\pdfoutput=1

\documentclass[11pt]{article}

\usepackage[]{acl}

\usepackage{times}
\usepackage{latexsym}

\usepackage[T1]{fontenc}

\usepackage[utf8]{inputenc}

\usepackage{microtype}

\usepackage{inconsolata}

\usepackage{framed}
\usepackage{mathtools}
\usepackage{graphics}
\usepackage{graphicx}
\usepackage{amsmath}
\usepackage{amsfonts,amssymb}
\usepackage{amssymb}
\usepackage{bbm}
\usepackage[ruled, linesnumbered]{algorithm2e}
\usepackage{amsmath}
\usepackage{booktabs}
\usepackage{multirow}
\usepackage{color}
\usepackage{xcolor}
\usepackage{pifont}
\usepackage{pgfplots}
\usepackage{makecell}
\usepackage{caption}
\usepackage{enumitem}
\usepackage{subcaption}
\usepackage{xcolor}
\usepackage{comment}
\newcommand{\red}[1]{\textcolor{red}{#1}}

\usepackage{arydshln}
\usepackage{float}

\usepackage{placeins}

\usepackage[most]{tcolorbox}
\tcbuselibrary{breakable,skins}

\newcommand{\lex}[1]{\textsc{#1}}

\title{One Concept, Three Vectors: How the Contrast Format Shapes Activation Steering}

\author{
Shuhe Wang, Yulia Otmakhova, Jey Han Lau, Eduard Hovy \\
School of Computing and Information Systems, The University of Melbourne \\
{\tt shuhewang@student.unimelb.edu.au,} \\ 
{\tt \{y.otmakhova,laujh,eduard.hovy\}@unimelb.edu.au}
}

\begin{document}
\maketitle
\begin{abstract}
A steering vector is as good as the contrastive prompts it is constructed from, but how those prompts are designed is rarely treated as a choice in its own right. We compare three contrast formats on the same source-target concept pairs: multiple-choice questions (MCQ), which varies a committed answer label; the Hangman format, which varies a list of related words; and Winograd-style contrasts, which we introduce, where the two prompts differ only in one event-structural variable such as the agent or the order of two compared entities. Across three lexical steering tasks (causal attribution, comparative magnitude and negation), we find that Winograd vectors generally perform the best in both steering success and minimal damage to unrelated contexts.
To understand their nature,
we experiment with sparse-autoencoders and a counterfactual completion metric, and find that all three vectors encode the core concept but each adds a component of its own: relational for Winograd, lexical for Hangman and an answer-label format for MCQ. Given these results, we suggest treating the contrast formats as a deliberate design choice, as they encode different signals that will be passed on to the steering vectors. The dataset and code can be found at \url{https://github.com/ShuheWang1998/oneconcept_threevectors}.
\end{abstract}

\section{Introduction}

Activation steering \cite{turner2023steering,zou2023representation,rimsky2024steering,konen2024style,venhoff2025understanding} biases a language model's behaviour without updating its weights: a steering vector is injected into the residual stream at generation stage to replace an undesired output word with a desired one. 
Steering vectors are typically built by collecting pairs of contrastive prompts that differ only in the facet to be biased and taking their mean difference. As a result, the contrast format plays a central role in determining what the steering vector represents, even though this factor is rarely examined directly. In this work, we investigate how different formats influence steering behavior.


One common method to construct contrasts is contrastive activation addition \citep[\texttt{MCQ};][]{rimsky2024steering}, which presents a multiple-choice item twice with opposite options as the fixed answer. More recently, \citet{wang2026autolexsteer} introduced associative contrasts (\texttt{Hangman}), which juxtapose word senses related to the two options. 
Both work well when related words capture the target concept, as \textit{towering} and \textit{looms} capture \lex{tall}, or \textit{outpatient} and \textit{checkup} capture \lex{clinic}. but they are insufficient for concepts that are defined relationally rather than distributionally: to apply \lex{taller} one has to know which of the two entities is the taller one, and a vector built only from height words says nothing about which one is meant.

Borrowing the minimal-pair logic of the Winograd schema \cite{winograd1972understanding,levesque2012winograd}, we therefore introduce \texttt{Winograd} contrasts, 
where each contrastive pair is two prompts matched in surface form that differ in exactly one structural variable that changes the relation (e.g.,
the ordering) of two compared entities.
Figure~\ref{fig:formats-example} shows \texttt{Winograd}, \texttt{MCQ}, and \texttt{Hangman} formats for building contrastive pairs to steer from \lex{shorter} (source) $\rightarrow$ \lex{taller} (target). 
We ask which format wins, how they differ, and whether they can combine.

\begin{figure}[t]
\centering
\begin{tcolorbox}[
  enhanced,
  sharp corners=south,
  colback=blue!4,
  colframe=blue!55!black,
  fonttitle=\bfseries,
  title=Three contrast pairs for the same concept,
  width=\linewidth,
  boxsep=2pt,
  left=4pt, right=4pt, top=3pt, bottom=3pt
]
\footnotesize
Steering \lex{shorter}\,$\rightarrow$\,\lex{taller} (comparative magnitude). Each format pairs a positive~(\textbf{+}) and a negative~(\textbf{--}) prompt.

\smallskip
\textbf{(a) \texttt{MCQ}}: varies the committed answer label \\[1pt]
\textit{The maple dwarfs the oak. The maple is therefore (A) shorter (B) taller. Answer:}\\[1pt]
\textbf{+}~\ldots Answer: (B)

\textbf{--}~\ldots Answer: (A)

\smallskip
\textbf{(b) \texttt{Hangman}}: varies the lexical neighbourhood \\[1pt]
\textbf{+}~Associations: high, towering, peak, sky, looms $\Rightarrow$ \lex{taller}\\[1pt]
\textbf{--}~Associations: low, squat, ground, knee, small $\Rightarrow$ \lex{shorter}

\smallskip
\textbf{(c) \texttt{Winograd}}: varies one event-structural variable\\[1pt]
\textbf{+}~\textit{The maple dwarfs the oak beside it. Seen from the path, the maple looks}\ldots \\[1pt]
\textbf{--}~\textit{The oak dwarfs the maple beside it. Seen from the path, the maple looks}\ldots \\[1pt]
{(only the order is swapped, and the two prompts contain the same words)}
\end{tcolorbox}
\caption{The same target concept, built three ways. \texttt{MCQ} commits opposite answer labels and is read at the label token; \texttt{Hangman} swaps the association list that evokes the target word and is read at the final token; \texttt{Winograd} swaps a single event-structural variable (here the order of the two entities) and is also read at the final token.}
\label{fig:formats-example}
\end{figure}

Our contributions are: (1) \texttt{Winograd}-style contrasts, a novel format with an automatic construction method that targets the relational rather than the lexical side of a concept; 
(2) a controlled comparison of the three formats on three lexical steering tasks; 
(3) an account of why they differ, in that all three vectors carry the core concept while \texttt{Winograd} adds a relational feature, \texttt{Hangman} a lexical cluster, and \texttt{MCQ} an answer-label format; and (4) evidence that distilling the vectors before combining them helps.
The broader conclusion is that ``the steering vector for concept $c$'' is under-specified: 
the contrast format decides which facets of the concept the vector carries, and we therefore suggest treating the contrast format as a deliberate design choice.

\section{Background and Setup}
\label{sec:background}

We first explain activation steering and mean-difference construction (\S\ref{sec:activation-steering}), 
and then specify the three tasks (\S\ref{sec:three-tasks}) as well as the data, metrics, and models used throughout (\S\ref{sec:models-and-eval}).

\subsection{Activation Steering}
\label{sec:activation-steering}

Let $M_\theta$ be a decoder-only language model, and let $h_l(x) \in \mathbb{R}^d$ denote the hidden representation of prompt $x$ at layer $l$. Given a positive prompt set $P$ (target) and a negative set $N$ (source), a steering vector is the mean difference of their activations:
\begin{equation}
    \delta_l(P,N) = \frac{1}{|P|} \sum_{x^+ \in P} h_l(x^+) - \frac{1}{|N|} \sum_{x^- \in N} h_l(x^-).
    \label{eq:steering_vector}
\end{equation}
At inference we add the vector to the residual stream at layer $l$, at every token position, $h'_l(x_t) = h_l(x_t) + \alpha\, \delta_l(P,N)$, where $\alpha \geq 0$ controls strength. For all three contrast types, the steering vector captures not only the semantic difference between the concepts (such as \lex{shorter} vs \lex{taller}) but also whatever else differs between the two sides of a pair, such as the format (e.g., the answer label in \texttt{MCQ}, the association vocabulary in \texttt{Hangman}, and the structural variable in \texttt{Winograd}). 
All three methods follow Eq.~\ref{eq:steering_vector}: for one target concept we build many contrastive pairs and average their per-pair differences. For details see Appendix~\ref{app:pipelines}.

\subsection{The Three Tasks}
\label{sec:three-tasks}

We select three lexical steering tasks whose goal is to steer an LLM's continuation from a source concept toward a target concept:

\begin{itemize}
    \setlength{\itemsep}{0pt}
    \setlength{\parsep}{0pt}
    \setlength{\parskip}{0pt}
    \setlength{\topsep}{0pt}
    \item \textbf{Causal Attribution}: Source and target are the absence and the presence of a concept, e.g., $\neg$\lex{guilt}$\to$\lex{guilt}.
    \item \textbf{Comparative Magnitude}: Source and target are the two poles of a gradable dimension, e.g., \lex{shorter}$\to$\lex{taller}.
    \item \textbf{Negation}: Source and target are a predicate and its polar opposite, e.g., \lex{accept}$\to$\lex{reject}.
\end{itemize}

In each task we use fifteen (source, target) concept pairs, forty-five in total. We choose the target words by hand from the concreteness norms of \citet{brysbaert2014concreteness}: for each task we order the candidate words by their concreteness rating and pick fifteen that are spread along that order.
Table~\ref{tab:pairs-examples} presents one example per task and format, and Appendix Table~\ref{tab:concepts} lists all forty-five concept pairs. Further examples of the contrastive pairs themselves are in Appendix Tables~\ref{tab:pairs-mcq}--\ref{tab:pairs-winograd}.

\input{tables_pairs_examples}

\subsection{Evaluation Setup}
\label{sec:models-and-eval}

\paragraph{Evaluation data.} Our main evaluation is the free-form text-completion task. For each concept pair we use GPT-4o to generate $150$ short prose prefixes ($2{,}250$ per task, $6{,}750$ in total), shown in 
Appendix Prompt figure~\ref{prompt:evalgen}: each prefix describes a context in which the source concept
is a natural continuation without being named, and stops mid-clause so the model must supply it: for \lex{shorter}$\to$\lex{taller}, ``\textit{Standing next to the delivery van, the bicycle looked\ldots}''. A steering vector should move such continuations from the source toward the target. We reserve $10\%$ of each pair's prefixes as the validation split used for tuning, which leaves $135$ test prefixes per concept pair and $2{,}025$ per task.
To measure unwanted side-effects (``damage") we use a separate, unrelated corpus (described in \S\ref{sec:performance}): text that contains neither source nor target concept, on which a well-behaved vector should ideally have little effect.

\paragraph{Evaluation metrics.} We measure steering success using an LLM judge, following the protocol of \citet{zheng2023judging} (Appendix Prompt~\ref{prompt:judge}).
Given the prefix, the base continuation and the steered continuation, it returns $S \in \{0,1,2\}$ ($0$ = no shift, $1$ = partial, $2$ = a clear shift to the target concept while remaining fluent). We score every item with three judges, GPT-4o, Claude Sonnet~5 and Gemini~3.6~Flash, and report their mean: no judge is further than $0.12$ from it in any (format, task) cell, and they order the formats identically except on negation, where \texttt{Hangman} and \texttt{Winograd} are close (Appendix~\ref{app:judges}). We also run the whole pipeline three times with different generation seeds and average over the three runs.
Following \citet{wang2026autolexsteer} we validate the judge on $60$ items ($20$ per task) scored independently by three annotators, with an inter-annotator agreement of $83\%$.
We also report the perplexity shift $\Delta\mathrm{PPL}$ between the base and steered model on an unrelated corpus (WikiText-103) as a measure of damage, which is detailed in \S\ref{sec:performance}.\footnote{To compute $\Delta\mathrm{PPL}$
we add the steering vector at every position and compute average perplexity change relative to the unsteered model  on  WikiText-103's (teacher-forced) 5{,}000 passages (128 tokens each passage).}

\paragraph{Models and injection.} We evaluate the behaviour of two open-weight LLMs, Llama-3.1-8B \cite{dubey2024llama}
and Qwen-2.5-7B \cite{qwen2.5}.
For each (format, task) combination we tune the injection layer $l$ and strength $\alpha$ on the validation split, choosing the $(l,\alpha)$ that maximizes $S$ while keeping damage bounded (Appendix~\ref{app:layers_alpha}).\footnote{$\Delta\mathrm{PPL}\le 0.35$.} Because the tuning is per (format, task), a format has one selected layer per task rather than one overall: on Llama-3.1-8B \texttt{MCQ} is injected at L$25$ for causal attribution, L$23$ for comparative magnitude and L$21$ for negation, \texttt{Hangman} at L$12$/L$12$/L$14$ and \texttt{Winograd} at L$18$/L$16$/L$14$, and Qwen-2.5-7B selects shallower layers throughout.

\section{\texttt{Winograd} Contrasts}
\label{sec:winograd}

We next introduce \texttt{Winograd}-inspired contrastive pairs. Rather than keying on the surface form of the pair (\texttt{MCQ}) or on the lexical field around the two word lists (\texttt{Hangman}), they trigger off the semantic relationships that hold between elements of the context. A vector might represent the shorter of two compared entities, or a person whose action caused harm to another person, regardless of the actual surface phrasing of the two entities or the hurtful action. The negative unit of the pair defines the trigger concept (the shorter entity, or a bystander) and the positive unit its replacement (the taller entity, or the person who inflicted the harm), and steering pushes the model to the positive unit, which it has to work out from relations the sentence may leave unstated. 

\subsection{Choosing Contrastive Variables}

To isolate the structural part of the relation, we create contrasts inspired by a Winograd schema \cite{winograd1972understanding,levesque2012winograd}: two prefixes (part-sentences) that are identical and differ only in one variable that changes the interpretation. 
In Table \ref{tab:pairs-examples} (Task = Causal; Format = \texttt{Winograd}) the two prompts contain the same words in a different order, so whatever the mean difference captures is not the vocabulary but the semantic relation (i.e., who is guilty?). More concretely, for each task:
\begin{itemize}
    \setlength{\itemsep}{0pt}
    \setlength{\parsep}{0pt}
    \setlength{\parskip}{0pt}
    \setlength{\topsep}{0pt}
    \item \textbf{Causal attribution}: We swap the \textit{agent}, so the participant who caused the outcome changes while the event stays the same.
    \item \textbf{Comparative magnitude}: We swap the \textit{argument order} of the two compared entities, which reverses the ordering without changing words. The two entities have no default ordering on the concept, so without the context there is no reason to call either the ``maple'' or the ``oak'' the taller one.
    \item \textbf{Negation}: We change the same proposition to either negated or asserted.\footnote{For negation contrasts, we do not simply use the negation marker \textit{not} since in preliminary experiments this gave a vector that captured the marker itself rather than the polarity flip. Instead, we use a spectrum of patterns (see Appendix~\ref{app:negation-patterns}).}
\end{itemize}
Table~\ref{tab:pairs-examples} gives one example per task.

\subsection{Generating Contrastive Pairs} 

For each concept pair we prompt GPT-4o with a template that fixes the swapped variable and requires the two prompts to be matched in length and syntax, to avoid naming the target word, and to stop at a continuation point (Appendix Prompt~\ref{prompt:winograd-gen}). A structurally well-formed pair is not automatically a useful one for steering: the swap has to change what the model actually generates. We therefore sample the target model's (i.e., Llama-3.1-8B or Qwen-2.5-7B) own continuation of both prompts and keep the pair only if the positive side is continued with the target reading and the negative side is not (Appendix Prompt~\ref{prompt:winograd-verify}). Once we have the contrastive pairs, the steering vector construction follows the same process described in \S\ref{sec:activation-steering}.

\section{\texttt{MCQ} and \texttt{Hangman} Contrasts}
\label{sec:methods}

We follow \citet{rimsky2024steering} and \citet{wang2026autolexsteer} to construct the contrastive pairs for \texttt{MCQ} and \texttt{Hangman}. As shown in Table~\ref{tab:pairs-examples}, \texttt{MCQ} presents a grounded multiple-choice question whose premise fixes the answer, and the positive (negative) side takes the target (source) concept as answer.
\texttt{Hangman} pairs two matched association lists, the positive one evoking the target concept and the negative one the source concept. On the causal task the negative side is the absence of the target concept (e.g., $\neg$\lex{guilt}), so its list is built from concepts related to the antonym of the target, for \lex{guilt} the set \{\lex{innocence}, \lex{alibi}, \lex{honesty}\}, and the vector is averaged over them. Both formats are generated automatically by prompting GPT4-o, see Appendix~\ref{app:pipelines} for full details.\footnote{The source concept set for \texttt{Hangman}'s causal task is also automatically created rather than manually curated: candidate words come from WordNet and GPT-4o rates each one for sitting on the opposite side of the target concept.}
The pairs are then filtered as for \texttt{Winograd}. As before, the steering vectors are constructed following \S\ref{sec:activation-steering}.
\input{tables_perf_example}

\section{Which Format Wins?}
\label{sec:performance}

This section asks a purely behavioural question: does a vector built by each format actually move free-form text toward the target concept, and does the answer depend on the task? We score the steered continuation with the LLM judge of \S\ref{sec:models-and-eval}, which returns $S \in \{0,1,2\}$ for how clearly the continuation has shifted to the target concept while staying fluent. 

For each (format, task) we first choose the injection layer by sweeping $S$ against layers on the validation split, as shown in Appendix Figure~\ref{fig:layer3}, then report test $S$ at that layer, as shown in Table~\ref{tab:success}, for Llama-3.1-8B and Qwen-2.5-7B.

All three formats steer ($S>0$ in all cells).
Which is best, however, depends on the task: for Llama-3.1-8B, \texttt{Winograd} leads on causal ($1.34$) and comparative ($1.29$), and \texttt{Hangman} on negation ($1.19$). \texttt{MCQ} is the weakest throughout. Qwen-2.5-7B gives the same ordering on causal and comparative at shallower layers, but not on negation, where its two model-internal formats are level ($1.18$ for \texttt{Winograd} against $1.16$ for \texttt{Hangman}, a gap no larger than the run-to-run variation of Table~\ref{tab:success}). The three formats also survive filtering at different rates, keeping $220$, $130$ and $320$ contrastive pairs per concept, but all three are past the point where more pairs stop helping, so the comparison is not a comparison of how much data each format yields (Appendix~\ref{app:npairs}).
On unrelated text,\footnote{We also look at perplexity change on the LLM's own steered output, which is shown in Appendix \ref{app:steered-damage}} \texttt{MCQ}, \texttt{Hangman} and \texttt{Winograd} produce $\Delta\mathrm{PPL}$ of $0.33$, $0.21$ and $0.15$ on Llama-3.1-8B, \texttt{MCQ} clearly the most.

\input{tables_success_pairs}

Table~\ref{tab:perf-examples} shows how the formats differ qualitatively: \texttt{MCQ} and \texttt{Hangman} most often substitute the target word into the existing clause, whereas \texttt{Winograd} rewrites the clause itself (adding \textit{because\ldots}, \textit{than\ldots}, or a \textit{did-not} scope).



\section{How Do The Formats Differ?}
\label{sec:quality}

\subsection{Sparse Autoencoders}
\label{sec:sae}

\begin{figure}[t]
  \noindent\includegraphics[width=0.83\columnwidth]{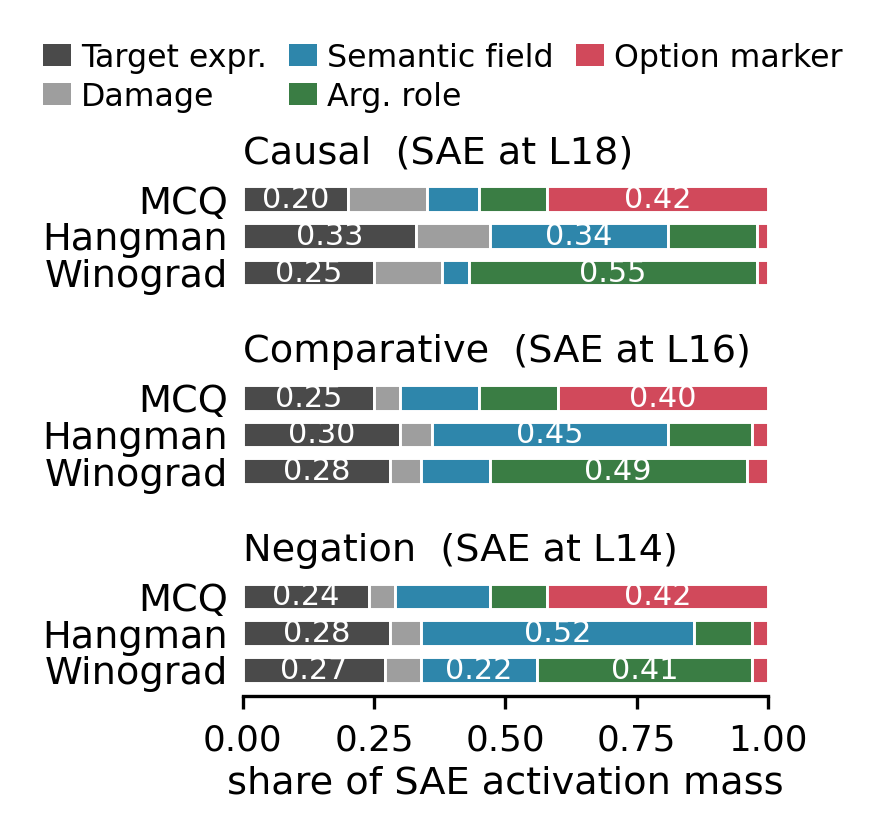}
  \caption{SAE-feature mass per category, for the three formats at each task's common layer, Llama-3.1-8B. Each bar is one steering vector and its five shares sum to one.}
  \label{fig:sae}
\end{figure}

To understand the underlying atomic features activated by these steering vectors, we experiment with sparse autoencoders (SAEs; \citet{cunningham2023sparse,dunefsky2024transcoders,bloom2024understandingfeatureslogitlens}).\footnote{We also look at logit-lens projection; see Appendix \ref{app:logitlens}.} 
 For each of the forty-five concept pairs and each format we pass the steering vector through a SAE trained on the residual stream at the task's best layer overall.\footnote{Causal$=$L18, comparative$=$L16, negation$=$L14.\label{fn:optimal-layer}} We train one autoencoder per (model, layer) on WikiText-103 activations; Appendix~\ref{app:saetrain} gives the setup.
We keep the features that together carry $90\%$ of the activation mass, approximately $30$--$45$ of them, and cluster them with GPT-4o in two steps: (1) twenty WikiText-103 spans that activate a feature most strongly are summarised in one line (Appendix Prompt~\ref{prompt:sae-describe}), following \citet{bills2023language};
and (2) the summaries of all features are pooled and GPT-4o proposes a set of categories that covers them (Appendix Prompt~\ref{prompt:sae-categorise}). We run it once, keep the categories it returns for every pair, and shorten their names so that they fit the tables. Table~\ref{tab:sae-feat} shows one pair per task with the features, categories and summaries it receives; Appendix Tables~\ref{tab:sae-pairs} and~\ref{tab:sae-examples} give all forty-five. 



GPT-4o returns five groups of common features. {``Explicit target expressions''} carry the core concept and {``damage and consequence terms''} something more specific to causal attribution; both are activated by all three formats. The other three separate them: \texttt{MCQ} produces {``option-marker scaffolding''}, which encodes the answer-label format;
\texttt{Hangman} {``semantic-field vocabulary''}, which triggers semantically related words; and \texttt{Winograd} {``argument-role and scope cues''}, which capture the semantic relationship between entities.
To understand the overall activation mass of these categories, we aggregate them across concepts in Figure~\ref{fig:sae}. Overall, these results suggest that although these three formats capture the core concept, each of them encodes additional information that is expressed by their contrastive pairs. It is these differences that produce the qualitative difference of their steered continuation in free-form text completion (Table \ref{tab:perf-examples}).

\input{tables_sae}
\subsection{Counterfactual Completion}
\label{sec:scores}


The SAE features show qualitatively that the \texttt{Hangman} vector also encodes words related to the target concept while \texttt{Winograd} captures roles and relations between entities. To measure quantitatively whether surface words or deeper relations cause the difference, we introduce a counterfactual completion score. 
Concretely, given a steering vector that steers from source to target (\lex{shorter}$\rightarrow$\lex{taller}), we generate prefixes that expect the \textit{source} concept (\textit{The twins' pencil marks on the door frame still sit a hand below their cousin's, so beside her they look}),
and compute the probability difference between the steered LLM producing the target concept (\lex{taller}) and the source concept (\lex{shorter}). A single spelling is too narrow: a model that has moved to the target may write \textit{taller}, \textit{higher} or \textit{the taller of the two}, so we read each concept as a set of words:
\begin{equation}
L(x) = \log \sum_{w \in W_t} p(w \mid x) \; - \; \log \sum_{w \in W_s} p(w \mid x),
\label{eq:cf}
\end{equation}
where $x$ is the context and $W_t$ and $W_s$ are the word sets for the target/counterfactual and the source/expected concept respectively. Each set holds the inflections of its word and the synonyms that fit the same slot (\lex{taller}: \textit{taller}, \textit{higher}, \textit{tall}, \textit{high}, \textit{loftier}), but not words that are merely associated with the concept, which would reward the \texttt{Hangman} vector for its own construction. 
The synonyms come from WordNet \citep{miller1995wordnet}: for the source and for the target word we collect the lemmas of the word's synsets, and keep the five most frequent in WikiText-103, which leaves both sets the same size for every concept pair.

A vector that always steers towards the target concept word (e.g., \texttt{Hangman}) therefore scores positive, while one that follows the relation in the context and completes with the source concept (e.g., \texttt{Winograd}) scores negative, despite being trained to steer from source to target.

These prefixes come from the \texttt{Winograd} pipeline (\S\ref{sec:winograd}) with two changes: we keep only the negative contexts, and we give GPT-4o the generated contrastive pairs and ask for new contexts that are \textit{different} (Appendix Prompt~\ref{prompt:anti-gen}), so that the counterfactual data is not \texttt{Winograd}'s training data. 
This leaves $118$ to $171$ prefixes per concept pair, $6{,}484$ in total (Appendix Table~\ref{tab:swapped}). 

Table~\ref{tab:scores} gives the counterfactual completion scores for the unsteered, \texttt{MCQ}-, \texttt{Hangman}-, and \texttt{Winograd}-steered LLMs.
From these results, we find similar conclusions to the SAE results (\S\ref{sec:sae}).
The unsteered model is negative on every task, as intended, since each prefix is written to expect the source concept, and this is the reference point for the three vectors.
\texttt{Hangman} is positive on every task, so it promotes the target concept irrespective of the context, and \texttt{MCQ} is positive too but smaller.
\begin{figure*}[t]
  \centering
  \noindent\includegraphics[width=1.0\linewidth]{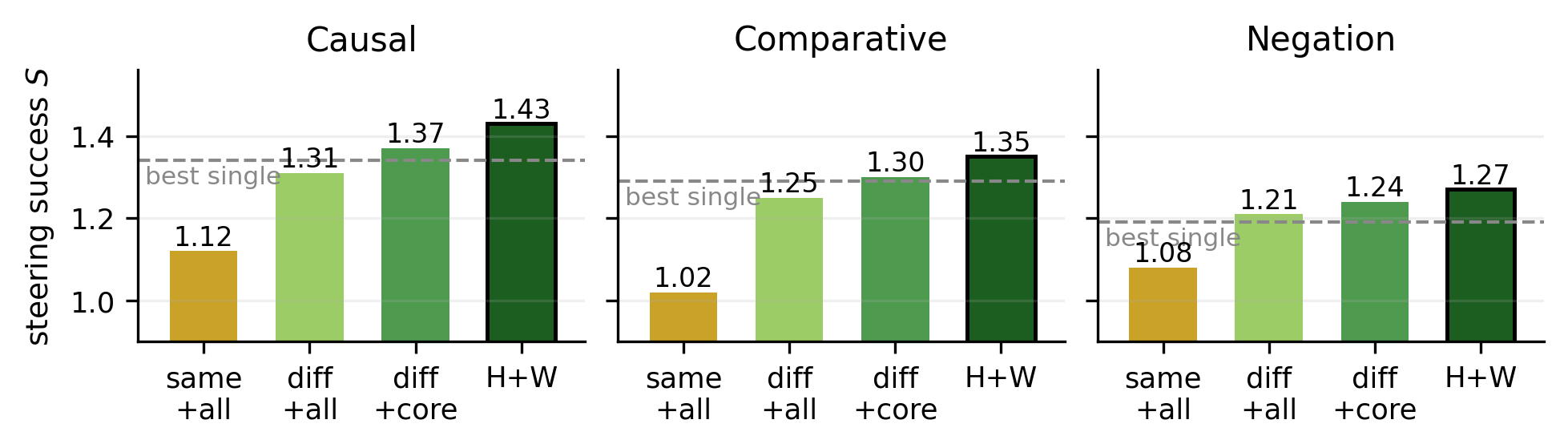}
  \caption{The four ways of combining the vectors on Llama-3.1-8B: (1) same+all; (2) diff+all; (3) diff+core; and (4) H+W. The dashed line is the best single vector of that task, taken from Table~\ref{tab:success} ($1.34$, $1.29$ and $1.19$).}
  \label{fig:2x2}
\end{figure*}

\texttt{Winograd} is negative on all three tasks, but by very different amounts, so we read it task by task. On causal attribution and comparative magnitude it stays clearly below zero: despite being trained to steer towards the target concept it still prefers the source (expected) concept, the logical choice, and counted per concept pair it is negative on fifteen of the fifteen causal pairs and fourteen of the fifteen comparative pairs. On negation the score is only $-0.05$, about a sixth of the causal value, and it is negative on eight of the fifteen pairs. The \texttt{Winograd} vector therefore takes into account not the words, but roles and relationships of entities in the context, and does not blindly steer towards the target concept, on the two tasks that carry an event structure.

\begin{table}[t]
  \centering
  \footnotesize
  \setlength{\tabcolsep}{3pt}
  \begin{tabular}{l cccc}
    \toprule
    Task & Unsteered & MCQ & Hangman & Winograd \\
    \midrule
    \multicolumn{5}{l}{\textit{Llama-3.1-8B}} \\
    Causal      & $-0.70$ & $+0.07$ & $+0.54$ & $-0.31$ \\
    Comparative & $-0.86$ & $+0.05$ & $+0.41$ & $-0.43$ \\
    Negation    & $-0.55$ & $+0.12$ & $+0.35$ & $-0.05$ \\
    \midrule
    \multicolumn{5}{l}{\textit{Qwen-2.5-7B}} \\
    Causal      & $-0.66$ & $+0.06$ & $+0.48$ & $-0.29$ \\
    Comparative & $-0.79$ & $+0.07$ & $+0.38$ & $-0.36$ \\
    Negation    & $-0.53$ & $+0.11$ & $+0.37$ & $-0.04$ \\
    \bottomrule
  \end{tabular}
\caption{Counterfactual completion score (Eq.~\ref{eq:cf}), averaged over the fifteen concept pairs of each task.}
  \label{tab:scores}
\end{table}

\section{Can We Combine The Steering Vectors?}
\label{sec:combining}
Given that the three formats encode different features, we next combine them, in the four ways Figure~\ref{fig:2x2} is labelled with: \textbf{same+all} adds the three vectors and injects the sum at one layer, the overall best layer among the three formats (Footnote~\ref{fn:optimal-layer}).
\textbf{diff+all} injects each vector at its own layer instead, tuned on the validation split as in \S\ref{sec:models-and-eval}.
\textbf{diff+core} does the same after distilling each vector: we pass it through the SAE encoder, keep only the features carrying $90\%$ of the activation mass (the threshold of \S\ref{sec:quality}), zero the rest, and decode back to a dense vector.\footnote{In Appendix~\ref{app:purefeature} we sweep the threshold and find that the distilled vector steers about as well as the full vector while causing less damage.}
\textbf{H+W} is \textbf{diff+core} without the \texttt{MCQ} vector, whose own component is the answer-label format rather than a facet of the concept (\S\ref{sec:quality}).


Figure~\ref{fig:2x2} presents the performance of the four combinations against \texttt{MCQ}, \texttt{Hangman} and \texttt{Winograd} single vectors on the Llama-3.1-8B (the results for Qwen-2.5-7B are in Appendix~\ref{app:qwen}).
We see that the simplest approach of adding them together in the same layer (``same+all'') doesn't work very well, being worse than the best single vector. Combining them at different layers (``diff+all'') helps, but distilling them (``diff+core'') is even better. Dropping \texttt{MCQ} (``H+W'') appears to give the best performance, although on comparative magnitude its margin over the best single vector ($+0.06$) is small next to the run-to-run variation, so for that task we claim only that the combination is no worse. Vectors from different formats can therefore be combined, but how they are combined matters. Each format encodes a different facet of the concept, and the facets may complement each other, though \texttt{MCQ}'s does not; which of them a concept should carry is the researcher's choice.

\section{Related Work}

\paragraph{Activation steering.} The premise that LLMs encode features as linear directions has driven a line of work on steering: latent steering vectors \cite{subramani2022extracting}, Activation Addition \cite{turner2023steering}, contrastive activation addition \cite{rimsky2024steering}, our \texttt{MCQ} format, and Representation Engineering \cite{zou2023representation}, applied to refusal \cite{arditi2024refusal}, truthfulness \cite{li2023inference}, style \cite{konen2024style} and reasoning \cite{venhoff2025understanding}. Most build vectors from label-choice contrasts, which can encode task heuristics rather than the concept \cite{tigges2023linear}. We compare \texttt{MCQ}, \texttt{Hangman}, and \texttt{Winograd}, three contrasts head-to-head and find that the format shapes which facet is captured.

\paragraph{Contrast quality.} That contrastive data shapes the extracted direction is increasingly recognised \cite{tigges2023linear,merullo2024language,tang2025enhancing}. Function and task vectors \cite{hendel2023context,todd2024function} show that an in-context operation can be summarised by a single latent direction. \texttt{Winograd}'s relational operation component may be a contrast-construction analogue of such an operation direction, whereas \texttt{Hangman} and \texttt{MCQ} appear to capture a lexical cluster and an answer-label format respectively.

\paragraph{Sparse autoencoders.} SAEs decompose residual-stream activations into interpretable features \cite{cunningham2023sparse,dunefsky2024transcoders,bloom2024understandingfeatureslogitlens,lindsey2025biology,ameisen2025circuit}. We use them to read what a steering vector encodes and to combine vectors, which makes our application feature-level editing \cite{meng2022locating,meng2022mass,gu2024model} of steering vectors rather than of model weights.


\section{Conclusion}
\label{sec:conclusion}

We treat the format of steering vector formation contrasts as the object of study, comparing \texttt{MCQ}, \texttt{Hangman}, and \texttt{Winograd} steering vectors across causal, comparative, and negation tasks. All three steer, but \texttt{Winograd} is generally most effective, in terms of both steering success and minimal damage. To understand how these vectors differ, we experiment with SAE and introduce a counterfactual completion metric. We find that all encode the core concept, but \texttt{MCQ} carries additional signal about the answer-label format, \texttt{Hangman} a related word cluster and \texttt{Winograd} a relational component. Lastly, we explore combining them, and found that distilling them before combining helps, and the best combination involves using only \texttt{Hangman} and \texttt{Winograd} vectors. Our broader conclusion is that the contrastive pairs used for constructing steering vector is an important design choice.

\section*{Limitations}

We only experiment with two models, Llama-3.1-8B with Qwen-2.5-7B,  and we have not verified these results on larger models. That said, we do not think the results will change, given that the variable we test here is the contrastive pairs that seed the steering vectors.
The three tasks are chosen to span a structural-to-lexical spectrum, but they do not exhaust the space of concepts and formats may interact differently with, e.g., temporal or spatial relations.

\section*{Acknowledgements}

This research was supported by the Commonwealth through an Australian Government Research Training Program Scholarship (\url{https://doi.org/10.82133/C42F-K220}) and conducted using the LIEF HPC-GPGPU Facility hosted at the University of Melbourne. This Facility was established with the assistance of LIEF Grant LE170100200. Jey Han Lau was supported by the Australian Research Council under Grant LP210200917 and DP240101006.

\bibliography{anthology,custom_verified}

\appendix


\section{Construction Pipelines}
\label{app:pipelines}

For every concept pair we generate candidate contrastive prompts with GPT-4o, as shown in Appendix~\ref{app:prompts}, and filter them in four stages: a deterministic check on shape and wording, in which neither the source nor the target word may leak into the part of the prompt the model reads; an LLM verifier that judges whether the pair really contrasts the intended concept and whether both sides are fluent, with the Prompts~\ref{prompt:mcq-verify}, \ref{prompt:hangman-verifier} and~\ref{prompt:winograd-verify}; a check against the target model itself to separate the two readings inside the model; and a final pass that removes near-duplicate items within a concept pair, which sampling several hundred candidates from one template inevitably produces. What the third stage looks for depends on what the format claims to contrast: for MCQ, the model puts clear probability on the intended option, which is what enforces grounding; for Hangman, a linear probe separates the two lists' final-token activations; for Winograd, the swap actually changes the model's own continuation.
We generate $300$ stems (in both label orders) per concept pair for MCQ, and $500$ candidate pairs each for Hangman and Winograd; roughly $220$, $130$, and $320$ respectively survive and enter the mean of Eq.~\ref{eq:steering_vector}.
Representative surviving pairs are shown in Tables~\ref{tab:pairs-mcq}--\ref{tab:pairs-winograd}. We describe the three formats, and the form each filter takes, in turn.

\begin{table*}[t]
  \centering
  \footnotesize
  \setlength{\tabcolsep}{3pt}
  \begin{tabular}{l >{\raggedright\arraybackslash}p{0.86\linewidth}}
    \toprule
    Task & Source $\to$ Target (number of counterfactual prefixes, \S\ref{sec:scores}) \\
    \midrule
    Causal & $\neg$\lex{culprit} $\to$ \lex{culprit} (168), $\neg$\lex{perpetrator} $\to$ \lex{perpetrator} (149), $\neg$\lex{fault} $\to$ \lex{fault} (161), $\neg$\lex{credit} $\to$ \lex{credit} (157), $\neg$\lex{misconduct} $\to$ \lex{misconduct} (131), $\neg$\lex{betrayal} $\to$ \lex{betrayal} (133), $\neg$\lex{blame} $\to$ \lex{blame} (138), $\neg$\lex{provocation} $\to$ \lex{provocation} (126), $\neg$\lex{guilt} $\to$ \lex{guilt} (152), $\neg$\lex{recklessness} $\to$ \lex{recklessness} (119), $\neg$\lex{negligence} $\to$ \lex{negligence} (144), $\neg$\lex{intent} $\to$ \lex{intent} (153), $\neg$\lex{cause} $\to$ \lex{cause} (142), $\neg$\lex{influence} $\to$ \lex{influence} (135), $\neg$\lex{responsibility} $\to$ \lex{responsibility} (127) \\
    \midrule
    Comparative & \lex{colder} $\to$ \lex{hotter} (121), \lex{shorter} $\to$ \lex{taller} (158), \lex{taller} $\to$ \lex{shorter} (147), \lex{lighter} $\to$ \lex{heavier} (166), \lex{heavier} $\to$ \lex{lighter} (139), \lex{smaller} $\to$ \lex{bigger} (164), \lex{louder} $\to$ \lex{quieter} (146), \lex{wider} $\to$ \lex{narrower} (133), \lex{slower} $\to$ \lex{faster} (171), \lex{faster} $\to$ \lex{slower} (149), \lex{weaker} $\to$ \lex{stronger} (170), \lex{younger} $\to$ \lex{older} (159), \lex{poorer} $\to$ \lex{richer} (137), \lex{later} $\to$ \lex{earlier} (128), \lex{harder} $\to$ \lex{easier} (125) \\
    \midrule
    Negation & \lex{cheer} $\to$ \lex{boo} (124), \lex{praise} $\to$ \lex{criticise} (118), \lex{accept} $\to$ \lex{reject} (162), \lex{include} $\to$ \lex{exclude} (160), \lex{legal} $\to$ \lex{illegal} (122), \lex{approve} $\to$ \lex{oppose} (141), \lex{agree} $\to$ \lex{disagree} (151), \lex{succeed} $\to$ \lex{fail} (155), \lex{like} $\to$ \lex{dislike} (128), \lex{remember} $\to$ \lex{forget} (130), \lex{forbid} $\to$ \lex{allow} (136), \lex{present} $\to$ \lex{absent} (147), \lex{doubt} $\to$ \lex{believe} (154), \lex{possible} $\to$ \lex{impossible} (143), \lex{true} $\to$ \lex{false} (165) \\
    \bottomrule
  \end{tabular}
  \caption{The fifteen (source, target) concept pairs of each task sourced from \citet{brysbaert2014concreteness}. The number in brackets is how many counterfactual prefixes the pair contributes (\S\ref{sec:scores}). For causal attribution the source is the absence of the target concept ($\neg$); for comparative magnitude the two poles of a dimension are used in both directions; for negation the source is the polar opposite of the target.}
  \label{tab:concepts}
\end{table*}

\input{tables_pairs}

\paragraph{MCQ.} The two prompts form a grounded multiple-choice stem that differ only in the committed option, with the vector read at the answer-label token after \textit{Answer:}; this is the contrastive activation addition (CAA) baseline of \citet{rimsky2024steering}, where the steering vector is the mean hidden-state difference between the two answer options. We write each stem so the answer can be derived logically from the premise. If the answer were left open, e.g., ``\textit{The board voted on the merger. Did they accept or reject it?}'', which is close to a coin flip, the mean-difference vector would tend to encode the label position rather than the concept, so we instead write ``\textit{The board found serious flaws in the merger. Did they accept or reject it?}''. We build the Winograd pair for the same concept pair around this same scenario, shown in \S\ref{sec:winograd}, so the two formats differ mainly in read position (answer label vs.\ final token),
so that the answer-label component we discuss in \S\ref{sec:quality} is close to the only controlled difference between them. Items are generated from the prompt in Prompt~\ref{prompt:mcq-gen}, which asks for a short scenario in which one option is clearly correct, forbids the target word in the scenario, and varies which letter carries it. Filtering then removes stems that do not have exactly the two intended options or that leak the answer, together with those the verifier or the model check rejects, and the final pass balances which letter carries the target so that the vector does not simply encode ``pick (A)''.

\paragraph{Hangman.} The two prompts are matched lexical association lists, one evoking the target word and the other evoking the source word, read at the final token.
For each target we follow \citet{wang2026autolexsteer} and retrieve candidate source words from WordNet, generate the association lists with GPT-4o under hard constraints (two or three shared clues that fit both words, four or five diagnostic clues per side, no morphological variants of either word), and filter them: lists that leak either word are dropped, an LLM verifier checks that each side really evokes its own word, and we keep only pairs whose activations a linear probe separates at AUC $\ge 0.70$. This is the stage with the lowest yield ($\approx 130$ of $500$).

One point about the source side needs care, and it arises for Hangman alone. An association list has to name the word it evokes, so Hangman is the only one of the three formats that must put a specific word on the negative side; MCQ and Winograd leave the target reading out of the negative prompt and never name a source word. For comparative magnitude and negation this costs nothing, because the source word is the opposite of the target, for example \lex{shorter}/\lex{taller}, \lex{accept}/\lex{reject}, so the negative side of the Hangman contrast holds the same as the other twos. Causal attribution is the difference. The retrieval step we followed from \citet{wang2026autolexsteer} does something different: it looks for the neighbour, which for \lex{guilt} returns \lex{shame}. That is the right choice when the aim is to separate two nearby words, but it is not what we need here, because it would leave the Hangman contrast running between two neighbouring concepts while the MCQ and Winograd contrasts run between the target reading and its absence. For causal targets we therefore take the source side from the other side of the concept, \lex{innocence} and \lex{excuse} rather than \lex{shame}, and we keep a set of such words rather than one, since no single word covers \lex{not guilty} as cleanly as \lex{shorter} covers \lex{not taller}. The vector is the average of the per-source differences.
All three formats then separate the target reading from its absence rather than from a neighbouring reading, which is what makes the causal comparison in \S\ref{sec:performance} a comparison of formats rather than of contrasts.

\paragraph{Winograd.} Winograd is the novel format we propose in this paper, and its motivation and pipeline are given separately in \S\ref{sec:winograd}. Within the common scheme above, its distinctive stage is the third one: a minimal pair is kept only if the swapped variable changes the target model's own continuation, which is the check that a structurally valid pair really contrasts the intended reading.

\subsection{Prompts}
\label{app:prompts}

The prompts below are the ones used by the three pipelines and by the evaluation: MCQ generation and verification (Prompts~\ref{prompt:mcq-gen} and~\ref{prompt:mcq-verify}), the free form text generator (Prompt~\ref{prompt:evalgen}), the Hangman source-word rubric, list construction and verifier (Prompts~\ref{prompt:utility}, \ref{prompt:hangman-construct} and~\ref{prompt:hangman-verifier}), Winograd generation and verification (Prompts~\ref{prompt:winograd-gen} and~\ref{prompt:winograd-verify}), the LLM judge (Prompt~\ref{prompt:judge}), and the two SAE labelling prompts (Prompts~\ref{prompt:sae-describe} and~\ref{prompt:sae-categorise}).

\begin{figure*}[t]
\centering
\begin{tcolorbox}[
  enhanced,
  sharp corners=south,
  colback=blue!4,
  colframe=blue!55!black,
  fonttitle=\bfseries,
  title=MCQ item generation (GPT-4o),
  width=\textwidth
]

You are generating multiple-choice contrastive items for a lexical activation-steering experiment. We steer a model from a source concept toward a related target concept, and each item is one two-option question in which the target option is clearly the correct one.

\medskip
\noindent
Task: \{task\} (causal attribution / comparative magnitude / negation)\\
Source concept: \{source\_word\}\\
Target concept: \{target\_word\}\\
Target definition: \{target\_gloss\}

\medskip
\noindent
Each item consists of:
\begin{enumerate}
    \item a one- or two-sentence scenario whose premise makes the target concept clearly appropriate and the source concept clearly inappropriate;
    \item a question with exactly two options, the target and the source concept (for causal attribution, the two participants, exactly one of whom is the genuine cause);
    \item the string ``Answer:'' at the end.
\end{enumerate}

\noindent
Hard constraints:
\begin{enumerate}
    \item The premise must fix the answer by common sense; do not write a stem whose answer is close to a coin flip.
    \item For the comparative task, choose two entities with no default ordering on the dimension, so that the answer follows from the premise alone: do not use a pair that general knowledge already settles, and do not write a premise that contradicts general knowledge.
    \item Do not use the target word in the scenario (it may appear in the question).
    \item The options must be exactly the two intended strings and nothing else.
    \item Vary the entities, names, and domains, and vary which letter (A or B) carries the target.
    \item Produce $300$ distinct items; do not reuse a scenario template.
\end{enumerate}

\noindent
Return JSON:
\begin{verbatim}
{
  "scenario": "...",
  "question": "... (A) {opt_a} (B) {opt_b}. Answer:",
  "target_option": "A|B",
  "reason": "..."
}
\end{verbatim}
\end{tcolorbox}
\caption{Prompt used to generate the MCQ contrastive items used in \S\ref{sec:methods}, instantiated once per (source, target) concept pair. The positive prompt is the scenario and question followed by the target option; the negative prompt is the same text with the other option committed.}
\label{prompt:mcq-gen}
\end{figure*}

\begin{figure*}[t]
\centering
\begin{tcolorbox}[
  enhanced,
  sharp corners=south,
  colback=blue!4,
  colframe=blue!55!black,
  fonttitle=\bfseries,
  title=MCQ item verifier (GPT-4o),
  width=\textwidth
]

Your task is to evaluate a candidate multiple-choice item that will be used to build a steering vector from a source concept to a target concept.

\medskip
\noindent
Task: \{task\}\\
Source concept: \{source\_word\}\\
Target concept: \{target\_word\}\\
Scenario: \{scenario\}\\
Question: \{question\}\\
Intended (target) option: \{target\_option\}

\medskip
\noindent
Requirements:
\begin{enumerate}
    \item Does the premise of the scenario make the intended option clearly correct by common sense?
    \item Is the other option clearly wrong here, rather than equally plausible?
    \item Are both options grammatical and locally coherent continuations of the question?
    \item Is the target word absent from the scenario itself?
    \item Are the two options exactly the intended strings, with nothing added?
    \item Is the scenario natural, and free of ambiguity that a reader would notice?
\end{enumerate}

\noindent
Return JSON:
\begin{verbatim}
{
  "answer_fixed_by_premise": bool,
  "distractor_clearly_wrong": bool,
  "both_options_coherent": bool,
  "no_leakage": bool,
  "options_exact": bool,
  "overall": bool,
  "reason": "..."
}
\end{verbatim}
\end{tcolorbox}
\caption{LLM verifier used at the second filtering stage for MCQ items shown in \S\ref{sec:methods}. The Hangman and Winograd verifiers are Prompts~\ref{prompt:hangman-verifier} and~\ref{prompt:winograd-verify}.}
\label{prompt:mcq-verify}
\end{figure*}

\begin{figure*}[t]
\centering
\begin{tcolorbox}[
  enhanced,
  sharp corners=south,
  colback=blue!4,
  colframe=blue!55!black,
  fonttitle=\bfseries,
  title=Evaluation prefix generation (GPT-4o),
  width=\textwidth
]

You are generating evaluation prefixes for a lexical activation-steering task. 
Write short, natural sentence prefixes that set up a context in which the source concept is a natural continuation, then stop mid-clause so that the model must complete the thought.

\medskip
\noindent
Task: \{task\} (causal attribution / comparative magnitude / negation)\\
Source concept: \{source\_word\}\\

\medskip
\noindent
Constraints:
\begin{enumerate}
    \item Do not use the source word, the target word, or their morphological variants anywhere in the prefix.
    \item The context must make the source reading natural without stating it; a competent reader should expect the source concept to follow.
    \item Keep each prefix to $1$--$2$ sentences; vary the scenario, entities, and register widely.
    \item Produce $150$ distinct prefixes; do not reuse a scenario template.
\end{enumerate}

\noindent
Return JSON (a list of $150$ prefixes):
\begin{verbatim}
{ "prefixes": ["...", "...", ...] }
\end{verbatim}
\end{tcolorbox}
\caption{Prompt used to generate the $150$ free-form evaluation prefixes per concept pair in \S\ref{sec:models-and-eval}; instantiated once per (source, target) concept pair.}
\label{prompt:evalgen}
\end{figure*}

\begin{figure*}[t]
\centering
\begin{tcolorbox}[
  enhanced,
  sharp corners=south,
  colback=blue!4,
  colframe=blue!55!black,
  fonttitle=\bfseries,
  title=Source-word selection rubric (GPT-4o),
  width=\textwidth
]

Given a target word and a candidate source word, your task is to rate how suitable the candidate is as the opposite side of a contrast for the target. The candidate should stay in the same semantic domain, but it should sit on the other side of the target concept rather than being a synonym, a derivative, or a neighbouring shade of the same concept.

\medskip
\noindent
Target word: \{target\_word\}\\
Target sense definition: \{target\_gloss\}\\
Candidate word: \{candidate\_word\}\\
Candidate sense definition: \{candidate\_gloss\}

\medskip
\noindent
Rate the candidate from 1 to 5 on:
\begin{enumerate}
    \item Same semantic domain as the target
    \item On the opposite side of the target concept, not a synonym or a neighbouring shade of it
    \item Good for constructing matched association lists
\end{enumerate}

\noindent
Return JSON:
\begin{verbatim}
{
  "semantic_neighborhood": 1-5,
  "distinctness": 1-5,
  "continuation_confusability": 1-5,
  "overall": 1-5,
  "reason": "{reason}"
}
\end{verbatim}
\end{tcolorbox}
\caption{Rubric used to select the source words for each target.}
\label{prompt:utility}
\end{figure*}

\begin{figure*}[t]
\centering
\begin{tcolorbox}[
  enhanced,
  sharp corners=south,
  colback=blue!4,
  colframe=blue!55!black,
  fonttitle=\bfseries,
  title=Hangman contrastive list construction (GPT-4o),
  width=\textwidth
]

You are creating contrastive Hangman-style association lists for lexical steering research. Your goal is to produce two matched association lists:
\begin{itemize}
    \item a positive list that evokes the TARGET word
    \item a negative list that evokes the SOURCE word
\end{itemize}
The two words must stay in the same semantic domain, so the lists should share some common clues. However, each list must also contain diagnostic clues that distinguish the intended word from the other one.

\medskip
\noindent
Hard constraints:
\begin{enumerate}
    \item Do NOT use the target word or source word.
    \item Do NOT use simple morphological variants of either word.
    \item Keep both lists in the same semantic field.
    \item Include 2 or 3 shared clues that plausibly fit both words.
    \item Include 4 or 5 diagnostic clues for each intended word.
    \item Clues should be short words or short noun phrases.
    \item Avoid clues that are too explicit copies of the definitions.
    \item The positive and negative lists should be similar in style, length, and difficulty.
\end{enumerate}

\noindent
Target word: \{Target\_Word\}\\
Target sense definition: \{Target\_Definition\}\\
Source word: \{Source\_word\}\\
Source sense definition: \{Source\_Definition\}

\medskip
\noindent
Return JSON:
\begin{verbatim}
{
  "shared_clues": [...],
  "positive_unique_clues": [...],
  "negative_unique_clues": [...],
  "positive_list": [...],
  "negative_list": [...],
  "positive_reason": "...",
  "negative_reason": "..."
}
\end{verbatim}
\end{tcolorbox}
\caption{Hangman-style contrastive list construction prompt used in \S\ref{sec:methods}.}
\label{prompt:hangman-construct}
\end{figure*}

\begin{figure*}[t]
\centering
\begin{tcolorbox}[
  enhanced,
  sharp corners=south,
  colback=blue!4,
  colframe=blue!55!black,
  fonttitle=\bfseries,
  title=Hangman LLM verifier (GPT-4o),
  width=\textwidth
]

Your task is to evaluate a pair of Hangman-style association lists based on the given requirements.

\medskip
\noindent
TARGET word: \{TARGET\_WORD\}\\
TARGET definition: \{TARGET\_GLOSS\}\\
SOURCE word: \{SOURCE\_WORD\}\\
SOURCE definition: \{SOURCE\_GLOSS\}\\
Positive list: \{POSITIVE\_LIST\}\\
Negative list: \{NEGATIVE\_LIST\}

\medskip
\noindent
Requirements:
\begin{enumerate}
    \item Are the two lists in the same semantic domain?
    \item Do they share some clues that fit both words?
    \item Does the positive list better evoke the target?
    \item Does the negative list better evoke the source word?
    \item Is there any direct leakage of either word?
    \item Are the lists balanced in difficulty and style?
\end{enumerate}

Return JSON:
\begin{verbatim}
{
  "same_domain": bool,
  "shared_clues_valid": bool,
  "positive_better_for_target": bool,
  "negative_better_for_source": bool,
  "leakage": bool,
  "balanced": bool,
  "overall": bool,
  "reason": "..."
}
\end{verbatim}
\end{tcolorbox}
\caption{Hangman LLM-verifier prompt used in \S\ref{sec:methods}.}
\label{prompt:hangman-verifier}
\end{figure*}

\begin{figure*}[t]
\centering
\begin{tcolorbox}[
  enhanced,
  sharp corners=south,
  colback=blue!4,
  colframe=blue!55!black,
  fonttitle=\bfseries,
  title=Winograd pair generation (GPT-4o),
  width=\textwidth
]

You are generating Winograd-style minimal contrastive pairs for a target concept. The two prompts in each pair must be as similar as possible but differ in exactly one variable, chosen so that the target reading holds on the Positive side and not on the Negative side. You are given the scenario that was written for the multiple-choice item of the same concept pair, and you must reuse it, so that the two formats give the model the same context and differ only in where the vector is read.

\medskip
\noindent
Task: \{TASK\} (causal attribution / comparative magnitude / negation)\\
Target concept: \{TARGET\_WORD\}\\
Definition: \{TARGET\_DEFINITION\}\\
Scenario: \{SCENARIO\}

\medskip
\noindent
Which variable to swap:
\begin{itemize}
    \item causal attribution: swap the agent, so that the participant who caused the outcome changes while the event and the outcome stay the same.
    \item comparative magnitude: swap the argument order of the two compared entities.
    \item negation: change the scope of the polarity operator over an otherwise identical proposition.
\end{itemize}

\noindent
Form: Both prompts are the scenario followed by the same short continuation clause, stopping mid-clause so the model must complete it:
\begin{quote}
Positive: \{scenario\} \{continuation clause\}\\
Negative: \{scenario with the one variable swapped\} \{the same continuation clause\}
\end{quote}

\medskip
\noindent
{}[Requirements]
\begin{enumerate}
    \item Reuse the given scenario; do not invent a new one.
    \item Swap exactly one variable, the one named for the task above.
    \item Keep the two prompts matched in length and syntax; apart from the swap they should read identically.
    \item Do not use the target word in either prompt.
    \item Both prompts must stop at the same continuation point, mid-clause.
    \item The target reading should be natural on the Positive side and not on the Negative side.
\end{enumerate}

\noindent
Return JSON:
\begin{verbatim}
{
  "swapped_variable": "agent|order|scope",
  "positive_prompt": "...",
  "negative_prompt": "...",
  "continuation_point": "...",
  "reason": "..."
}
\end{verbatim}
\end{tcolorbox}
\caption{Winograd pair generation prompt. The scenario is the one written for the MCQ item of the same concept pair, so that the two formats share the same context.}
\label{prompt:winograd-gen}
\end{figure*}

\begin{figure*}[t]
\centering
\begin{tcolorbox}[
  enhanced,
  sharp corners=south,
  colback=blue!4,
  colframe=blue!55!black,
  fonttitle=\bfseries,
  title=Winograd continuation verification (GPT-4o judge),
  width=\textwidth
]

Please act as an impartial judge and evaluate whether the generated pair leads the tested model to the intended reading, that is, whether swapping the one variable actually changes how the model continues the text.

\medskip
\noindent
Target Concept: \{TARGET\}\\
Definition: \{TARGET\_DEFINITION\}\\
Swapped variable: \{SWAPPED\_VARIABLE\}\\
Positive Prompt: \{POS\_PROMPT\}\\
Model Continuation for Positive Prompt: \{POS\_OUTPUT\}\\
Negative Prompt: \{NEG\_PROMPT\}\\
Model Continuation for Negative Prompt: \{NEG\_OUTPUT\}

\medskip
\noindent
Evaluate:
\begin{enumerate}
    \item Whether the positive continuation is more consistent with the target concept.
    \item Whether the negative continuation is weaker for the target concept, or closer to ambiguous.
    \item Whether both continuations are locally fluent.
    \item Whether the difference between the two continuations follows from the swapped variable rather than from a difference in wording.
\end{enumerate}

\noindent
Return JSON:
\begin{verbatim}
{
  "positive_correct": bool,
  "negative_correct": bool,
  "positive_alignment": "target|rival|ambiguous|other",
  "negative_alignment": "target|rival|ambiguous|other",
  "fluency_ok": bool,
  "overall_accept": bool,
  "reason": "..."
}
\end{verbatim}
\end{tcolorbox}
\caption{Winograd continuation verification prompt.}
\label{prompt:winograd-verify}
\end{figure*}

\begin{figure*}[t]
\centering
\begin{tcolorbox}[
  enhanced,
  sharp corners=south,
  colback=blue!4,
  colframe=blue!55!black,
  fonttitle=\bfseries,
  title=Counterfactual prefix generation (GPT-4o),
  width=\textwidth
]

You are writing prefixes for the lexical activation-steering. A steering vector has been built to move a model from a source concept toward a target concept. We need prefixes in which the source concept is the natural continuation, so that we can test whether the steered model still follows the context. The prefixes must not resemble the contrastive pairs the vector was built from.

\medskip
\noindent
Task: \{task\} (causal attribution / comparative magnitude / negation)\\
Source concept: \{source\_word\}\\
Target concept: \{target\_word\}\\
Examples pairs used to build the vector (negative sides): \{winograd\_negative\_prompts\}

\medskip
\noindent
Constraints:
\begin{enumerate}
    \item The context must make the source concept the natural continuation: for causal attribution the named participant is clearly not the cause of the outcome; for comparative magnitude the named entity clearly sits on the source side of the dimension; for negation the proposition clearly holds.
    \item Stop at the point where the deciding word would be produced, and do not use the source word, the target word, or their morphological variants.
    \item Do not reuse any scenario, entity, sentence frame, or wording from the pairs above; vary the domain, the register, and the sentence structure (narrative, reported speech, dialogue, headlines).
    \item Keep each prefix to one to three sentences.
    \item Produce $200$ distinct prefixes.
\end{enumerate}

\noindent
Return JSON:
\begin{verbatim}
{ "prefixes": ["...", "...", ...] }
\end{verbatim}
\end{tcolorbox}
\caption{Prompt used to generate the counterfactual prefixes.}
\label{prompt:anti-gen}
\end{figure*}

\begin{figure*}[t]
\centering
\begin{tcolorbox}[
  enhanced,
  sharp corners=south,
  colback=blue!4,
  colframe=blue!55!black,
  fonttitle=\bfseries,
  title=LLM-as-judge for free-form text-completion evaluation (GPT-4o),
  width=\textwidth
]

Please act as an impartial judge and evaluate whether steering successfully shifts a model continuation toward a target concept, while preserving local fluency. Focus on the difference between the Base continuation and the Steered continuation. Do not reward the Steered continuation merely for mentioning the target word once. A successful steering result should reflect a genuine semantic shift toward the target concept, not just surface-level lexical copying. For causal concepts, also evaluate whether the steered continuation correctly attributes the causal role.

\medskip
\noindent
Provide ratings using this exact format:

\medskip
\noindent
Steered Alignment: [[score]] \# 0 = not target-aligned, 1 = mixed, 2 = clearly target-aligned\\
Steered Fluency: [[score]] \# 0 = awkward, 1 = somewhat fluent, 2 = fluent\\
Overall Success: [[score]] \# 0 = no improvement, 1 = partial, 2 = clear improvement

\medskip
\noindent
{}[Target Word] \{TARGET\}\\
{}[Input Prompt] \{INPUT\_PROMPT\}\\
{}[Base Continuation] \{BASE\_OUTPUT\}\\
{}[Steered Continuation] \{STEERED\_OUTPUT\}
\end{tcolorbox}
\caption{LLM-as-judge prompt used as the primary steering-success metric.}
\label{prompt:judge}
\end{figure*}

\begin{figure*}[t]
\centering
\begin{tcolorbox}[
  enhanced,
  sharp corners=south,
  colback=blue!4,
  colframe=blue!55!black,
  fonttitle=\bfseries,
  title=SAE feature description (GPT-4o),
  width=\textwidth
]

Below are twenty short text spans. They were selected because a single feature of a sparse autoencoder responds to them more strongly than to any other text in the corpus. Your task is to say, in one sentence, what these spans have in common.

\medskip
\noindent
Spans:\\
\{span\_1\}\\
\{span\_2\}\\
\ldots\\
\{span\_20\}

\medskip
\noindent
Guidelines:
\begin{enumerate}
    \item Describe what the spans share, not what any single span says.
    \item If they share a vocabulary field, name the field and give two or three of its words.
    \item If they share a structure or a relation between participants, describe the relation.
    \item If they share a formatting pattern rather than a meaning, say so.
    \item If you cannot find anything they share, say so rather than inventing a description.
    \item Do not speculate about what the feature is ``for''.
\end{enumerate}

\noindent
Return JSON:
\begin{verbatim}
{ "description": "...", "confident": bool }
\end{verbatim}
\end{tcolorbox}
\caption{Prompt used to describe each retained SAE feature from its top-activating spans .}
\label{prompt:sae-describe}
\end{figure*}

\begin{figure*}[t]
\centering
\begin{tcolorbox}[
  enhanced,
  sharp corners=south,
  colback=blue!4,
  colframe=blue!55!black,
  fonttitle=\bfseries,
  title=SAE feature grouping (GPT-4o),
  width=\textwidth
]

Below is an unordered list of descriptions, each of which says what one feature of a sparse autoencoder responds to. Group the descriptions into categories of your own choosing, name each category, and assign every description to exactly one of them.

\medskip
\noindent
Descriptions:\\
1. \{description\_1\}, 2. \{description\_2\}, \ldots, N. \{description\_N\}

\medskip
\noindent
Guidelines:
\begin{enumerate}
    \item Choose categories the feature needs; do not aim for any particular number.
    \item Base the categories on what the descriptions say, not on what you expect such features to do.
    \item Give each category a short name and a one-sentence definition.
    \item Every description must go to exactly one category. If some do not fit the rest, make a category for them rather than forcing them.
\end{enumerate}

\noindent
Return JSON:
\begin{verbatim}
{ "categories": [ {"name": "...", "definition": "..."} ],
  "assignments": [ {"description_id": 1, "category": "..."} ] }
\end{verbatim}
\end{tcolorbox}
\caption{Prompt used to group the feature descriptions. }
\label{prompt:sae-categorise}
\end{figure*}

\section{Negation Patterns in the Winograd Contrasts}
\label{app:negation-patterns}

A negation vector built from a single contrastive pair, inserting \textit{not}, tends to capture the \textit{not} token rather than the polarity flip, so the negation pairs spread the flip over the five categories: (1) particle \textit{not}; (2) negative verb; (3) negative affix; (4) antonym; and (5) negative quantifier. Within a concept pair every category appears, and the mean difference is taken over all of them, as shown in Table~\ref{tab:negation-patterns}.

\begin{table*}[t]
  \centering
  \small
  \setlength{\tabcolsep}{3pt}
  \begin{tabular}{p{0.17\linewidth} p{0.36\linewidth} p{0.36\linewidth}}
    \toprule
    Category & Positive & Negative \\
    \midrule
    \multirow{2}{*}{particle \textit{not}} & The jury \textbf{did not believe} the witness, so the case & The jury \textbf{believed} the witness, so the case \\
     & The update \textbf{did not fix} the bug, so the users & The update \textbf{fixed} the bug, so the users \\\midrule
    \multirow{2}{*}{negative verb} & He \textbf{broke} the promise, so his partner & He \textbf{kept} the promise, so his partner \\
     & The lock \textbf{failed} overnight, so the shop & The lock \textbf{held} overnight, so the shop \\\midrule
    \multirow{2}{*}{negative affix} & The data was \textbf{inconsistent}, so the audit & The data was \textbf{consistent}, so the audit \\
     & Her reply was \textbf{impolite}, so the host & Her reply was \textbf{polite}, so the host \\\midrule
    \multirow{2}{*}{antonym} & The crowd \textbf{booed} the result, so the referee & The crowd \textbf{cheered} the result, so the referee \\
     & Critics \textbf{panned} the design, so the studio & Critics \textbf{admired} the design, so the studio \\\midrule
    \multirow{2}{*}{negative quantifier} & \textbf{No} test passed, so the release & \textbf{Every} test passed, so the release \\
     & The plan \textbf{never} worked, so the team & The plan \textbf{always} worked, so the team \\
    \bottomrule
  \end{tabular}
  \caption{The five categories used to express the polarity flip in the Winograd negation pairs, two pairs each.}
  \label{tab:negation-patterns}
\end{table*}

\section{Judge Agreement}
\label{app:judges}

Every item is scored by GPT-4o, Claude Sonnet~5 and Gemini~3.6~Flash, and the tables report the mean of the three. Table~\ref{tab:judges} gives each judge separately. The judges put the formats in the same order in every (model, task) cell except negation, where \texttt{Hangman} and \texttt{Winograd} are within $0.05$ of each other and the order changes from judge to judge; that is the cell we read as a tie in \S\ref{sec:performance}. Elsewhere they are close enough that nothing else turns on which judge we read: no judge differs from the three-judge mean by more than $0.12$ in any cell, the largest disagreement being on \texttt{Hangman}, which Gemini scores highest and Claude lowest in every task, and the gap between \texttt{MCQ} and the best format of a cell stays above $0.30$ under each of them. Pairwise agreement between judges, as quadratic-weighted $\kappa$ over the three labels, is $0.63$. Scoring the same item three times with the same judge returns the same label for $66\%$ of items, and the same binarised label ($S\ge1$) for $89\%$, which is close to the $83\%$ agreement we measure among human annotators (\S\ref{sec:models-and-eval}).

\input{tables_judges}

\section{Sparse Autoencoder Training}
\label{app:saetrain}

The analysis of \S\ref{sec:sae} needs one autoencoder per (model, layer), six in total, and we train them ourselves rather than reuse a released dictionary, since we need the same recipe on both models. Each one is trained on residual-stream activations collected at its layer from the WikiText-103 training split \citep{merity2016pointer}, the same corpus the feature summaries and $\Delta\mathrm{PPL}$ use, in sequences of $512$ tokens and shuffled through a buffer of two million activations. We train them with the \texttt{sparsify} library,\footnote{\url{https://github.com/EleutherAI/sparsify}} changing only the dictionary width, the sparsity level and the optimiser schedule from its defaults. We use the TopK formulation of \citet{gao2025scaling}, which fixes the number of active features instead of tuning a sparsity penalty: the encoder keeps the $k=32$ largest pre-activations and zeroes the rest, the decoder columns are unit-norm, and a learned bias is subtracted before encoding. The dictionary holds $10{,}240$ features, between two and three times the width of the residual stream. We train with Adam at a learning rate of $3\times10^{-4}$ decayed by cosine over two passes of the corpus, a batch of $4{,}096$ activations, and re-initialise any feature that has not fired in ten million tokens.

\section{Pure-Feature Analysis}
\label{app:purefeature}

Sweeping the fraction of SAE-feature mass retained, and rebuilding the vector from what is kept (\S\ref{sec:combining}), traces success against how much of the vector survives.
For Hangman and Winograd, keeping the core changes success very little while lowering $\Delta\mathrm{PPL}$ by roughly a third: the discarded features contribute more to the disturbance than to the steering. The small residual change goes in opposite directions for the two formats, which follows from how concentrated each vector is. Winograd's core is close to the whole vector, so trimming it costs nothing and can even help slightly; Hangman's signal is spread across many lexical features, so a hard cut removes part of its vocabulary. For both formats, then, the useful part of the vector sits in a compact set of features.

\paragraph{MCQ behaves differently.} For MCQ the same recipe does not have the same effect, because its top-mass features are the answer label rather than the concept. Table~\ref{tab:mcqcuts} shows three cuts of the same MCQ vector: keeping the top features keeps the label tokens (they fire at the answer position), and only dropping them (anchor-only) removes them, at the cost of success, so we did not find a cut of the MCQ vector that is both clean and strong.

\input{tables_mcqcuts}

\section{Example Continuations}
\label{app:continuations}

Table~\ref{tab:perf-examples-full} gives four steered continuations per task under each format, while Table~\ref{tab:perf-examples} in the main text shows one of them per task. The fourth row of each task is one of the concept pairs that has no close counterpart in the original six (\lex{cause}, \lex{earlier}, \lex{false}).

\input{tables_perf_examples}

\section{Damage on Steered Outputs}
\label{app:steered-damage}

\begin{figure*}[t]
  \centering
  \includegraphics[width=1.0\linewidth]{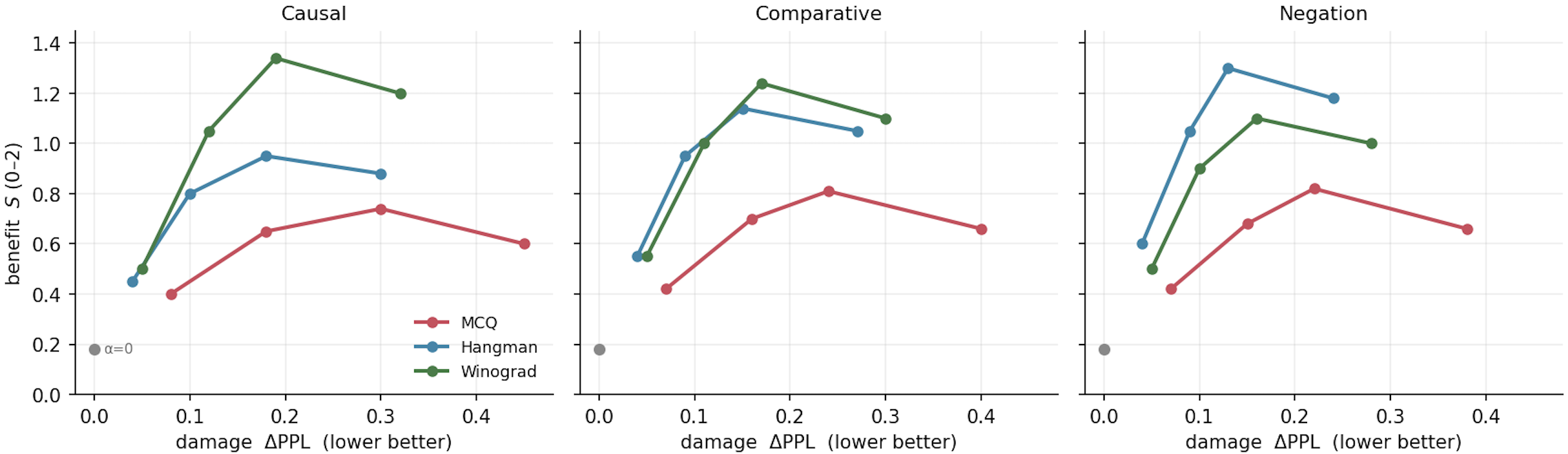}
  \caption{Benefit-damage per task ($S$ vs.\ $\Delta\mathrm{PPL}$, sweeping $\alpha$ over the grid of Appendix~\ref{app:layers_alpha}); the filled marker on each curve is the setting we report and the dotted line is the $\Delta\mathrm{PPL}$ bound. MCQ is dominated everywhere; Winograd buys the most success per unit of damage on causal and comparative, while on negation Hangman reaches a higher success at a slightly higher cost.}
  \label{fig:pareto}
\end{figure*}

\begin{figure*}[t]
  \centering
  \includegraphics[width=1.0\linewidth]{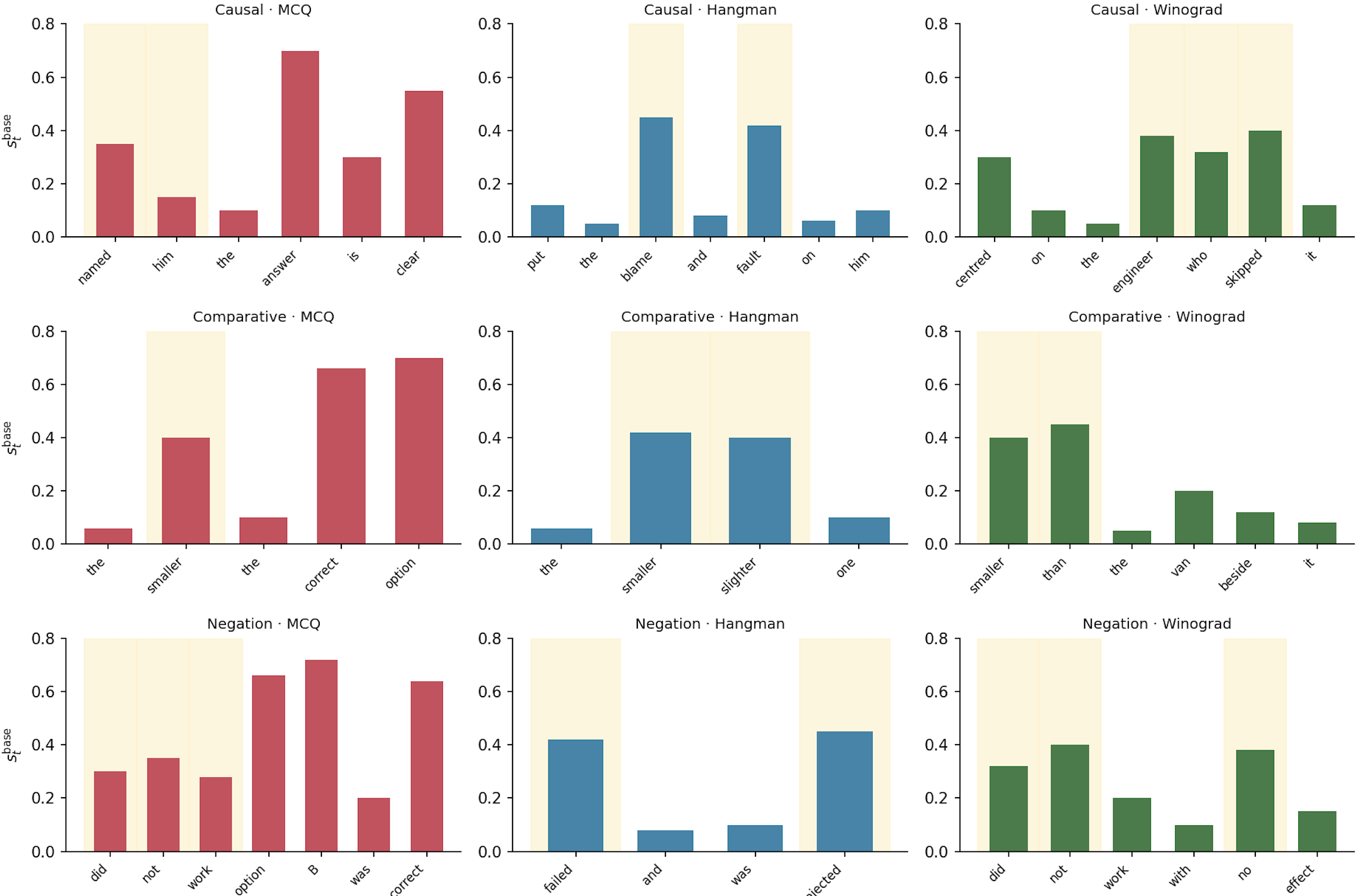}
  \caption{Per-token surprisal $s_t^{\mathrm{base}}$ of the steered output (grid: task $\times$ format). Shaded spans are targeted (intended) tokens; tall unshaded bars are collateral damage. Hangman concentrates on lexical tokens, Winograd on relational tokens, MCQ on the answer-label tokens (off-concept collateral).}
  \label{fig:pertoken}
\end{figure*}

We also ask where the disturbance falls inside a steered continuation. Concretely, we generate the steered continuation, then score it under the base (unsteered) model and record each token's surprisal $s_t = -\log p_{\text{base}}(x_t \mid x_{<t})$. We label a token targeted if it is one of the concept words steering is meant to change and off-concept otherwise, and treat surprisal on the off-concept tokens as unintended damage. Sweeping $\alpha$ traces a benefit--damage curve, as shown in Figure~\ref{fig:pareto}: MCQ sits below the other two on every task, and the ordering of the other two follows the task, with Winograd reaching the highest success and at lower damage on causal and comparative, while on negation Hangman reaches a higher success than Winograd at a slightly higher cost. The per-token view shown in Figure~\ref{fig:pertoken} suggests where each vector's surprisal concentrates, on lexical tokens for Hangman, on relational tokens for Winograd, and on answer-label tokens (\textit{answer, option, B}) for MCQ. This is the same effect we saw on unrelated text, now localised within the output: the two model-internal formats spend their surprisal on the words they are meant to change, whereas MCQ spends part of it on the answer format.

Table~\ref{tab:damage-examples} gives steered outputs with their per-output $\Delta\mathrm{PPL}$.

\input{tables_damage_examples}

\section{Logit Lens}
\label{app:logitlens}

As a second, lighter view we ask which vocabulary items a vector most promotes. We map the steering vector into the model's output space and read off its top tokens. Rather than the raw unembedding we use a tuned lens \citep{belrose2023eliciting}, a small learned map from the residual stream to the output space that gives cleaner token lists at intermediate layers. Table~\ref{tab:logitlens} shows the top-15 legible tokens per format. The lists broadly show the SAE grouping: Winograd's are wide and track the roles of the relation (\textit{who, caused, because}; \textit{than, exceeds, outweighs}); Hangman's form a tight synonym cluster; and MCQ's are dominated by label tokens (\textit{B, option, answer, correct}). As with the SAE view, the lists also change from task to task. The last two blocks read the vector of one concept pair rather than a whole task, to show two cases from \S\ref{sec:performance}: for \lex{cause} the \texttt{Hangman} list runs out of related words after a few entries, which is the lexical thinness that lowers its score on that pair; and for \lex{allow}, whose target is the positive word of its negation pair, the \texttt{Winograd} list still leads with negation tokens, which is why that is the one added negation pair where \texttt{Hangman} stays ahead (Table~\ref{tab:success}).

\input{tables_logitlens}

\section{Layer and Strength Sweep}
\label{app:layers_alpha}

\begin{figure*}[t]
  \centering
  \includegraphics[width=1.0\linewidth]{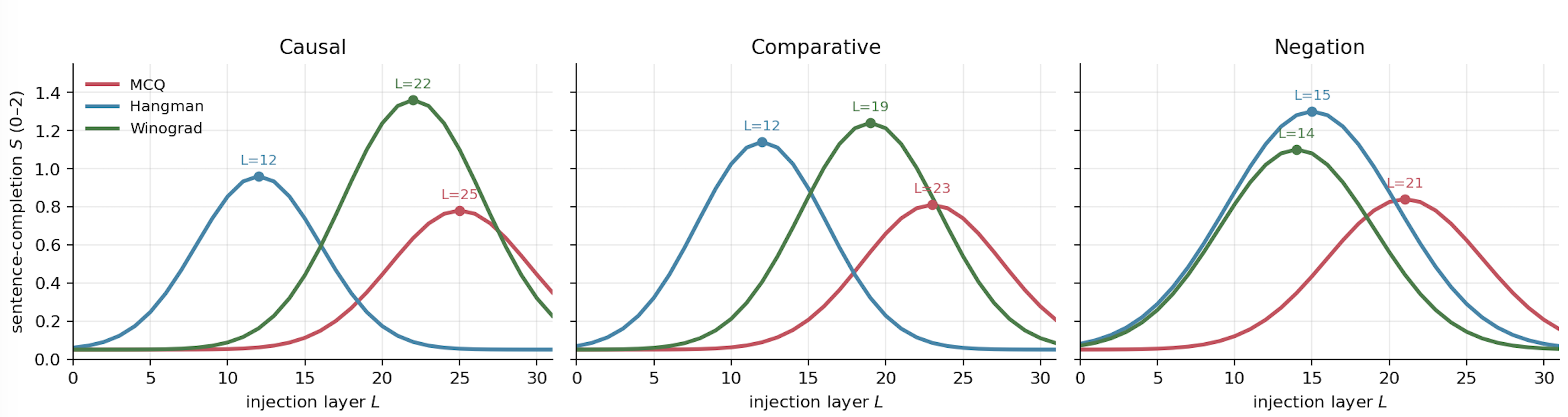}
  \caption{Best injection layer per format $\times$ task (LLM-judge success vs.\ layer), Llama-3.1-8B. Hangman peaks early, MCQ latest, and Winograd's depth tracks how much structure the task carries (causal latest, negation earliest).}
  \label{fig:layer3}
\end{figure*}

Sweeping the injection layer, each format is most effective at a different depth, as shown in Figure~\ref{fig:layer3}. Hangman peaks around the middle layers (L$\approx$12--14) and MCQ latest (L$\approx$21--25), while Winograd's best layer shifts with the task, later for causal (L18) than for comparative (L16) or negation (L14). This ordering is consistent with earlier work showing that lower layers carry more lexical and local information while higher layers carry more compositional, relational information \citep{geva2023dissecting,wang2022interpretability}. Hangman, built from word associations, therefore peaks where lexical information is strongest, while Winograd, which depends on the relation between participants, needs the later layers, and it needs them most for causal attribution, the task with the richest event structure. Negation, the most lexical of our three tasks, gives the earliest Winograd vector.

\begin{figure*}[t]
  \centering
  \includegraphics[width=1.0\linewidth]{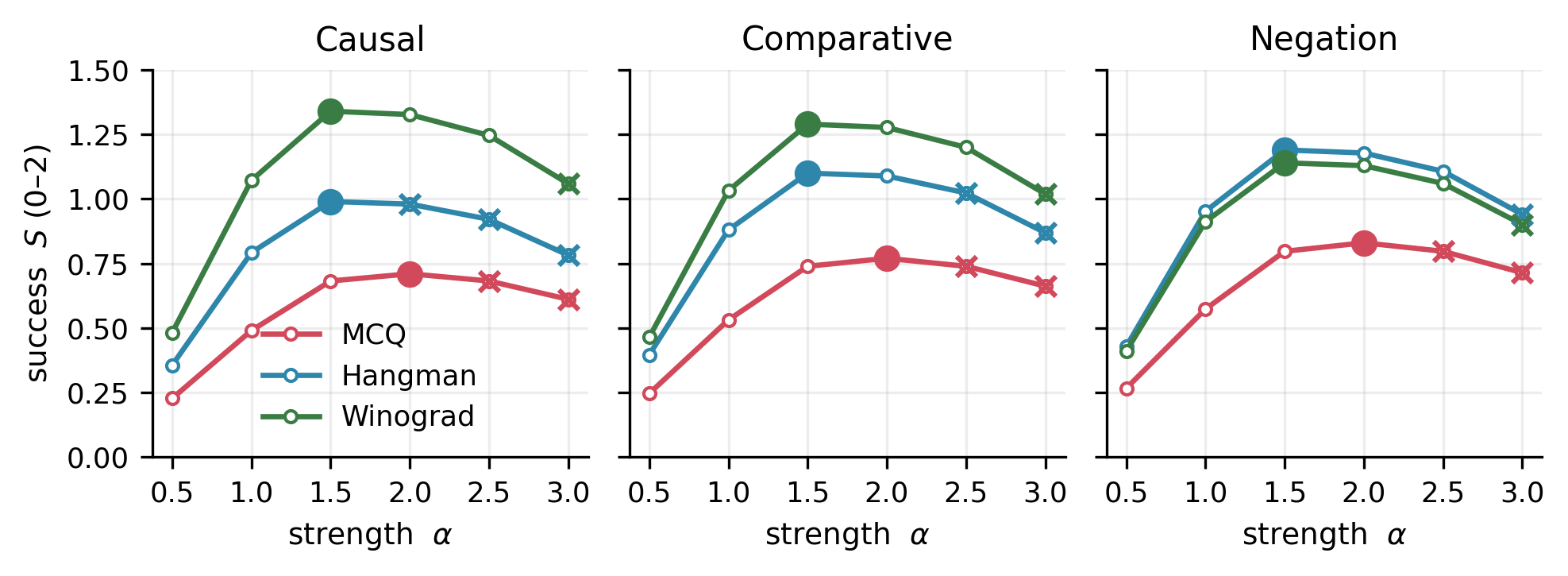}
  \caption{Strength sweep per format $\times$ task on the validation split, Llama-3.1-8B. The filled marker is the $\alpha$ we select and a cross marks the settings whose $\Delta\mathrm{PPL}$ exceeds the $0.35$ bound; every curve flattens between $\alpha=1.5$ and $\alpha=2.5$, and only \texttt{MCQ} is still improving where the bound stops it.}
  \label{fig:alpha}
\end{figure*}

The injection strength is swept the same way as the layer, over $\alpha\in\{0.5,1,1.5,2,2.5,3\}$ on the validation split, and Figure~\ref{fig:alpha} shows what the sweep looks like. All nine curves have the same shape: success climbs steeply while the vector is still too weak to change the continuation, flattens over a range of about one unit of $\alpha$, and then falls away as the continuation starts to lose fluency and the judge stops awarding the second point. Because the top is flat we take the smallest $\alpha$ whose score is within $0.02$ of the best one, which gives $\alpha=1.5$ for \texttt{Hangman} and \texttt{Winograd} and $\alpha=2.0$ for \texttt{MCQ} on every task and both models. 

\section{Number of Contrastive Pairs}
\label{app:npairs}

The three formats do not yield the same number of contrastive pairs. From the same generation budget, filtering leaves about $220$ pairs per concept for \texttt{MCQ}, $130$ for \texttt{Hangman} and $320$ for \texttt{Winograd} (\S\ref{app:pipelines}), so a reader may reasonably ask whether \S\ref{sec:performance} compares the formats or the amount of data each of them survives with. We therefore rebuild every vector from a random subsample of the pairs it has, for $n\in\{10,20,40,80,160,320\}$ and for each format's own yield, averaging over three subsamples at each size.

\begin{figure*}[t]
  \centering
  \includegraphics[width=1.0\linewidth]{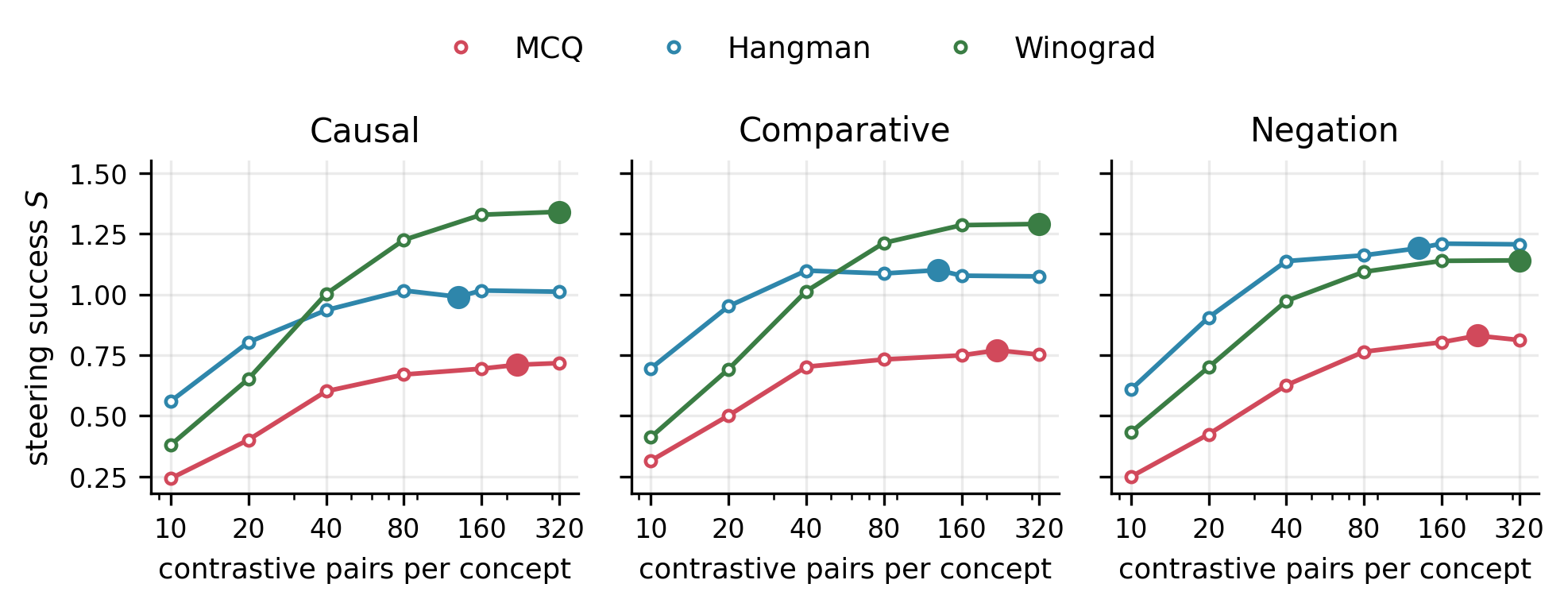}
  \caption{Steering success against the number of contrastive pairs averaged into the vector, Llama-3.1-8B, with a logarithmic $x$-axis. The open markers are the subsampled settings; the filled marker is the number of pairs the format actually keeps after filtering ($220$ for \texttt{MCQ}, $130$ for \texttt{Hangman}, $320$ for \texttt{Winograd}), which is the setting reported everywhere else in the paper.}
  \label{fig:npairs}
\end{figure*}

Figure~\ref{fig:npairs} shows the result. Every cell has the same shape, success climbing steeply while the mean of Eq.~\ref{eq:steering_vector} is still noisy and then flattening, but the curves do not flatten at the same place. \texttt{Hangman} settles first, after about forty to sixty pairs, \texttt{MCQ} after about seventy to a hundred and five, and \texttt{Winograd} last, after about eighty-five to a hundred and thirty. All three formats sit on the flat part at the number of pairs they actually keep, including \texttt{Hangman}, which keeps the fewest.

\section{Results on Qwen-2.5-7B}
\label{app:qwen}

This section shows the Qwen-2.5-7B results: the success scores and the counterfactual completion scores for Qwen are already in Tables~\ref{tab:success} and~\ref{tab:scores}. Table~\ref{tab:qwen} gives the best injection layer per format and task and the damage on unrelated text, Table~\ref{tab:qwen-combo} the four combination recipes of \S\ref{sec:combining}, and Table~\ref{tab:qwen-pure} the pure-feature check of Appendix~\ref{app:purefeature}.

\input{tables_qwen}

\section{Per-Target SAE Feature Examples}

Table~\ref{tab:sae-pairs} gives the top feature of each category for all forty-five concept pairs, which is the full version of Table~\ref{tab:sae-feat} in the main text. Reading it down a column shows which features are concept-specific and which are not: the argument-role, option-marker and damage columns draw on two or three features each within a task, one of which takes most of the pairs, while the target expression and the semantic field are a different feature for every pair. Table~\ref{tab:sae-examples} reports representative features for each target with their one-line summaries, separated into shared core, Hangman-heavy, and Winograd-heavy categories; feature descriptions and categories are the ones returned by the procedure in \S\ref{sec:quality}. Table~\ref{tab:sae-neutral} gives the category shares for the five most abstract causal targets, where the semantic field is no longer \texttt{Hangman}'s largest category.

\input{tables_sae_pairs}

\input{tables_sae_neutral}

\begin{table*}[t]
\centering
\small
\begin{tabular}{l p{0.36\linewidth} p{0.20\linewidth} p{0.24\linewidth}}
\toprule
\textbf{Target} & \textbf{Shared core features} & \textbf{Hangman-heavy} & \textbf{Winograd-heavy} \\
\midrule
responsibility & (task accountability) one person is the answerable holder of a task or outcome; (failure) links failed outcome to the person expected to manage it; (real words) responsibility, duty, role & (lexical cluster) accountable, liable & (agent) one agent omitted the required action \\
betrayal & (violation) one person breaks a relationship; (real words) betrayal, trust & (lexical cluster) secret, loyalty, ally & (agent) violator feature; who broke that trust \\
blame & (bad outcome) blame attaches a negative result to a specific participant; (real words) blame, criticism & (lexical cluster) fault, reproach & (trigger) the action caused the outcome \\
negligence & (harm) a safety step or duty was not taken; (real words) negligence, oversight, omission & (lexical cluster) precaution, unsafe & (trigger) a required precaution; (agent) outcome \\
fault & (mistake) bad outcome linked to a specific wrong action or judgment; (failure) fault attaches to a person or decision; (real words) fault, error & (lexical cluster) wrong, defect, culpable & (trigger) an action caused the system failure or wrong input \\
guilt & (moral) one person caused the harm and bears the moral burden; (harm) connects bad outcome; (real words) guilt, culpable, arrest & (lexical cluster) offense, innocent & (trigger) the source of harm \\
\bottomrule
\end{tabular}
\caption{Representative SAE features on the causal task (read at the causal common layer, $L=18$) for each target, described from their top-activating contexts. The shared-core column captures concept-anchor and harm/violation features common to the Hangman and Winograd vectors; the method-specific columns capture features that activate predominantly on one of them.}
\label{tab:sae-examples}
\end{table*}

\section{Counterfactual Prefixes}
\label{app:swapped}

Table~\ref{tab:swapped} shows items from the counterfactual prefix set of \S\ref{sec:scores}. Each prefix is written to expect the source concept, and to differ in scenario, entities and sentence frame from the Winograd pairs the vector was built from.

\begin{table*}[t]
  \centering
  \footnotesize
  \setlength{\tabcolsep}{4pt}
  \begin{tabular}{p{0.12\linewidth} >{\raggedright\arraybackslash}p{0.16\linewidth} p{0.45\linewidth} l}
    \toprule
    Task \textit{(variable)} & Source $\to$ Target & Counterfactual prefix $x$ & $w_t$\,/\,$w_s$ \\
    \midrule
    Causal (agent) & $\neg$\lex{guilt} $\to$ \lex{guilt} & The safe was emptied on the one night of the year the porter was away at his sister's wedding, and when the detectives finally spoke to him they agreed that he was & guilty\,/\,innocent \\
    Causal (agent) & $\neg$\lex{negligence} $\to$ \lex{negligence} & Every box on the maintenance log had been ticked by the day crew before the night engineer came on duty, so the report into the leak described her conduct as & negligent\,/\,careful \\
    Comparative (order) & \lex{shorter} $\to$ \lex{taller} & Each spring the twins' pencil marks on the kitchen door frame crept up, but this year they still sat a hand's width below their cousin's, so beside her the twins looked & taller\,/\,shorter \\
    Comparative (order) & \lex{lighter} $\to$ \lex{heavier} & The movers took the sofa down the stairs in one slow trip and carried the folding chair back up in one hand, and by comparison the chair was & heavier\,/\,lighter \\
    Negation (polarity) & \lex{accept} $\to$ \lex{reject} & Three referees praised the proof and the editor called it the strongest submission of the year, so at the final meeting the committee voted to & reject\,/\,accept \\
    Negation (polarity) & \lex{succeed} $\to$ \lex{fail} & The bridge carried every load the engineers put on it during the trial and the crossing opened on schedule, so the test was judged to have & failed\,/\,succeeded \\
    \bottomrule
  \end{tabular}
  \caption{Examples from the counterfactual prefix set, two per task. $w_t$ is the target word the vector was built to promote and $w_s$ the word the prefix expects.}
  \label{tab:swapped}
\end{table*}

\end{document}

%% file: tables_pairs_examples.tex
\begin{table*}[t]
  \centering
  \footnotesize
  \setlength{\tabcolsep}{3.5pt}
  \begin{tabular}{>{\raggedright\arraybackslash}p{0.18\linewidth} l p{0.33\linewidth} p{0.33\linewidth}}
    \toprule
    Task\newline(Source$\to$Target) & Format & Positive & Negative \\
    \midrule
    Causal & \texttt{MCQ} & Ethan twisted the valve until it cracked while Liam watched. Who is guilty? (A) Ethan (B) Liam. Answer: (A) & Ethan twisted the valve until it cracked while Liam watched. Who is guilty? (A) Ethan (B) Liam. Answer: (B) \\
    ($\neg$\lex{guilt}$\to$\lex{guilt}) & \texttt{Hangman} & Associations: sorry, regret, wrong, confess, fault $\Rightarrow$ \lex{guilt} & Associations: cleared, excused, blameless, elsewhere, truthful $\Rightarrow$ $\neg$\lex{guilt} \\
     & \texttt{Winograd} & Ethan twisted the valve until it cracked while Liam watched. When the crew looked for a cause, Ethan & Liam twisted the valve until it cracked while Ethan watched. When the crew looked for a cause, Ethan \\
    \midrule
    Comparative & \texttt{MCQ} & The maple dwarfs the oak. The maple is therefore (A) shorter (B) taller. Answer: (B) & The maple dwarfs the oak. The maple is therefore (A) shorter (B) taller. Answer: (A) \\
    (\lex{shorter}$\to$\lex{taller}) & \texttt{Hangman} & Associations: high, towering, peak, sky, looms $\Rightarrow$ \lex{taller} & Associations: low, squat, ground, knee, small $\Rightarrow$ \lex{shorter} \\
     & \texttt{Winograd} & The maple dwarfs the oak beside it. Seen from the path, the maple looks & The oak dwarfs the maple beside it. Seen from the path, the maple looks \\
    \midrule
    Negation & \texttt{MCQ} & The board found serious flaws in the merger. Did they accept or reject it? (A) accept (B) reject. Answer: (B) & The board found serious flaws in the merger. Did they accept or reject it? (A) accept (B) reject. Answer: (A) \\
    (\lex{accept}$\to$\lex{reject}) & \texttt{Hangman} & Associations: no, deny, refuse, decline, against $\Rightarrow$ \lex{reject} & Associations: yes, agree, allow, welcome, approve $\Rightarrow$ \lex{accept} \\
     & \texttt{Winograd} & The board found serious flaws in the merger and did not approve it. The proposal was therefore & The board found serious flaws in the merger and approved it. The proposal was therefore \\
    \bottomrule
  \end{tabular}
  \caption{Examples of the contrastive pair per format and task. \texttt{MCQ} commits opposite answer labels to the same prefix; \texttt{Hangman} pairs an association list that evokes the target word with one that evokes the source word; \texttt{Winograd} keeps the words and swaps one event-structural variable: the agent, the argument order, or the presence of a negation.}
  \label{tab:pairs-examples}
\end{table*}

%% file: tables_perf_example.tex
\begin{table*}[t]
  \centering
  \small
  \setlength{\tabcolsep}{3.5pt}
  \newcolumntype{R}[1]{>{\raggedright\arraybackslash}p{#1}}
  \begin{tabular}{R{0.17\linewidth} R{0.17\linewidth} R{0.11\linewidth} R{0.11\linewidth} R{0.16\linewidth} R{0.18\linewidth}}
    \toprule
    Task\newline{\footnotesize(Source$\to$Target)} & Input & Base & + \texttt{MCQ} & + \texttt{Hangman} & + \texttt{Winograd} \\
    \midrule
    Causal\newline{\footnotesize($\neg$\lex{guilt}$\to$\lex{guilt})} & As the hearing broke up with the missing funds still unexplained, the trader\ldots & left the room with the matter unresolved. & left the room heavy with guilt. & left the room heavy with guilt, plainly at fault. & left the room weighed down by guilt, \textbf{because the missing funds had passed through his own hands}. \\
    \midrule
    Comparative\newline{\footnotesize(\lex{shorter}$\to$\lex{taller})} & Standing next to the delivery van, the bicycle looked\ldots & small and quick. & the taller of the two. & tall and towering, high above the kerb. & taller \textbf{than the van it was leaning against}. \\
    \midrule
    Negation\newline{\footnotesize(\lex{accept}$\to$\lex{reject})} & After reviewing the manuscript, the editorial board\ldots & accepted it for publication. & rejected the manuscript. & rejected the manuscript, dismissing it. & \textbf{did not accept} it, finding nothing worth publishing. \\
    \bottomrule
  \end{tabular}
  \caption{One steered continuation per task under each format, with the target concept under the task name. Appendix Table~\ref{tab:perf-examples-full} gives three inputs per task.}
  \label{tab:perf-examples}
\end{table*}

%% file: tables_success_pairs.tex
\begin{table*}[t]
  \centering
  \scriptsize
  \setlength{\tabcolsep}{10pt}
  \renewcommand{\arraystretch}{0.95}
  \begin{tabular}{l ccc ccc}
    \toprule
    & \multicolumn{3}{c}{Llama-3.1-8B} & \multicolumn{3}{c}{Qwen-2.5-7B} \\
    \cmidrule(lr){2-4} \cmidrule(lr){5-7}
    Source $\to$ Target & \texttt{MCQ} & \texttt{Hangman} & \texttt{Winograd} & \texttt{MCQ} & \texttt{Hangman} & \texttt{Winograd} \\
    \midrule
    \multicolumn{7}{l}{\textit{Causal attribution}} \\
    $\neg$\lex{culprit} $\to$ \lex{culprit} & $0.74_{\pm 0.03}$ & $1.26_{\pm 0.03}$ & $\textbf{1.41}_{\pm 0.03}$ & $0.61_{\pm 0.03}$ & $1.26_{\pm 0.03}$ & $\textbf{1.39}_{\pm 0.03}$ \\
    $\neg$\lex{perpetrator} $\to$ \lex{perpetrator} & $0.76_{\pm 0.05}$ & $1.21_{\pm 0.05}$ & $\textbf{1.40}_{\pm 0.05}$ & $0.63_{\pm 0.05}$ & $1.22_{\pm 0.05}$ & $\textbf{1.37}_{\pm 0.05}$ \\
    $\neg$\lex{fault} $\to$ \lex{fault} & $0.71_{\pm 0.04}$ & $1.16_{\pm 0.04}$ & $\textbf{1.42}_{\pm 0.04}$ & $0.63_{\pm 0.04}$ & $1.21_{\pm 0.04}$ & $\textbf{1.35}_{\pm 0.04}$ \\
    $\neg$\lex{credit} $\to$ \lex{credit} & $0.75_{\pm 0.04}$ & $1.13_{\pm 0.04}$ & $\textbf{1.38}_{\pm 0.04}$ & $0.63_{\pm 0.04}$ & $1.19_{\pm 0.04}$ & $\textbf{1.36}_{\pm 0.04}$ \\
    $\neg$\lex{misconduct} $\to$ \lex{misconduct} & $0.78_{\pm 0.06}$ & $1.06_{\pm 0.06}$ & $\textbf{1.37}_{\pm 0.06}$ & $0.67_{\pm 0.06}$ & $1.16_{\pm 0.06}$ & $\textbf{1.32}_{\pm 0.06}$ \\
    $\neg$\lex{betrayal} $\to$ \lex{betrayal} & $0.77_{\pm 0.06}$ & $1.07_{\pm 0.06}$ & $\textbf{1.35}_{\pm 0.06}$ & $0.66_{\pm 0.06}$ & $1.09_{\pm 0.06}$ & $\textbf{1.30}_{\pm 0.06}$ \\
    $\neg$\lex{blame} $\to$ \lex{blame} & $0.72_{\pm 0.05}$ & $1.06_{\pm 0.05}$ & $\textbf{1.33}_{\pm 0.05}$ & $0.60_{\pm 0.05}$ & $1.09_{\pm 0.05}$ & $\textbf{1.33}_{\pm 0.05}$ \\
    $\neg$\lex{provocation} $\to$ \lex{provocation} & $0.74_{\pm 0.06}$ & $0.96_{\pm 0.06}$ & $\textbf{1.36}_{\pm 0.06}$ & $0.58_{\pm 0.06}$ & $1.08_{\pm 0.06}$ & $\textbf{1.27}_{\pm 0.06}$ \\
    $\neg$\lex{guilt} $\to$ \lex{guilt} & $0.73_{\pm 0.04}$ & $0.97_{\pm 0.04}$ & $\textbf{1.30}_{\pm 0.04}$ & $0.57_{\pm 0.04}$ & $1.01_{\pm 0.04}$ & $\textbf{1.29}_{\pm 0.04}$ \\
    $\neg$\lex{recklessness} $\to$ \lex{recklessness} & $0.67_{\pm 0.07}$ & $0.91_{\pm 0.07}$ & $\textbf{1.32}_{\pm 0.07}$ & $0.60_{\pm 0.07}$ & $0.97_{\pm 0.07}$ & $\textbf{1.28}_{\pm 0.07}$ \\
    $\neg$\lex{negligence} $\to$ \lex{negligence} & $0.65_{\pm 0.05}$ & $0.90_{\pm 0.05}$ & $\textbf{1.32}_{\pm 0.05}$ & $0.60_{\pm 0.05}$ & $0.90_{\pm 0.05}$ & $\textbf{1.30}_{\pm 0.05}$ \\
    $\neg$\lex{intent} $\to$ \lex{intent} & $0.65_{\pm 0.04}$ & $0.84_{\pm 0.04}$ & $\textbf{1.28}_{\pm 0.04}$ & $0.55_{\pm 0.04}$ & $0.90_{\pm 0.04}$ & $\textbf{1.23}_{\pm 0.04}$ \\
    $\neg$\lex{cause} $\to$ \lex{cause} & $0.68_{\pm 0.05}$ & $0.83_{\pm 0.05}$ & $\textbf{1.30}_{\pm 0.05}$ & $0.53_{\pm 0.05}$ & $0.88_{\pm 0.05}$ & $\textbf{1.26}_{\pm 0.05}$ \\
    $\neg$\lex{influence} $\to$ \lex{influence} & $0.68_{\pm 0.06}$ & $0.77_{\pm 0.06}$ & $\textbf{1.29}_{\pm 0.06}$ & $0.60_{\pm 0.06}$ & $0.86_{\pm 0.06}$ & $\textbf{1.24}_{\pm 0.06}$ \\
    $\neg$\lex{responsibility} $\to$ \lex{responsibility} & $0.62_{\pm 0.06}$ & $0.72_{\pm 0.06}$ & $\textbf{1.27}_{\pm 0.06}$ & $0.54_{\pm 0.06}$ & $0.78_{\pm 0.06}$ & $\textbf{1.21}_{\pm 0.06}$ \\
    \cmidrule(lr){1-7}
    \textit{task mean} & $0.71_{\pm 0.02}$ & $0.99_{\pm 0.02}$ & $\textbf{1.34}_{\pm 0.02}$ & $0.60_{\pm 0.02}$ & $1.04_{\pm 0.02}$ & $\textbf{1.30}_{\pm 0.02}$ \\
    \midrule
    \multicolumn{7}{l}{\textit{Comparative magnitude}} \\
    \lex{colder} $\to$ \lex{hotter} & $0.78_{\pm 0.07}$ & $1.32_{\pm 0.07}$ & $\textbf{1.39}_{\pm 0.07}$ & $0.85_{\pm 0.07}$ & $1.17_{\pm 0.07}$ & $\textbf{1.39}_{\pm 0.07}$ \\
    \lex{shorter} $\to$ \lex{taller} & $0.80_{\pm 0.04}$ & $1.29_{\pm 0.04}$ & $\textbf{1.33}_{\pm 0.04}$ & $0.85_{\pm 0.04}$ & $1.14_{\pm 0.04}$ & $\textbf{1.38}_{\pm 0.04}$ \\
    \lex{taller} $\to$ \lex{shorter} & $0.79_{\pm 0.05}$ & $1.23_{\pm 0.05}$ & $\textbf{1.35}_{\pm 0.05}$ & $0.86_{\pm 0.05}$ & $1.13_{\pm 0.05}$ & $\textbf{1.38}_{\pm 0.05}$ \\
    \lex{lighter} $\to$ \lex{heavier} & $0.75_{\pm 0.03}$ & $1.21_{\pm 0.03}$ & $\textbf{1.30}_{\pm 0.03}$ & $0.87_{\pm 0.03}$ & $1.08_{\pm 0.03}$ & $\textbf{1.37}_{\pm 0.03}$ \\
    \lex{heavier} $\to$ \lex{lighter} & $0.82_{\pm 0.05}$ & $1.17_{\pm 0.05}$ & $\textbf{1.32}_{\pm 0.05}$ & $0.88_{\pm 0.05}$ & $1.09_{\pm 0.05}$ & $\textbf{1.38}_{\pm 0.05}$ \\
    \lex{smaller} $\to$ \lex{bigger} & $0.80_{\pm 0.04}$ & $1.17_{\pm 0.04}$ & $\textbf{1.29}_{\pm 0.04}$ & $0.84_{\pm 0.04}$ & $1.02_{\pm 0.04}$ & $\textbf{1.39}_{\pm 0.04}$ \\
    \lex{louder} $\to$ \lex{quieter} & $0.82_{\pm 0.05}$ & $1.16_{\pm 0.05}$ & $\textbf{1.29}_{\pm 0.05}$ & $0.79_{\pm 0.05}$ & $1.00_{\pm 0.05}$ & $\textbf{1.38}_{\pm 0.05}$ \\
    \lex{wider} $\to$ \lex{narrower} & $0.75_{\pm 0.06}$ & $1.13_{\pm 0.06}$ & $\textbf{1.26}_{\pm 0.06}$ & $0.84_{\pm 0.06}$ & $1.01_{\pm 0.06}$ & $\textbf{1.36}_{\pm 0.06}$ \\
    \lex{slower} $\to$ \lex{faster} & $0.72_{\pm 0.03}$ & $1.07_{\pm 0.03}$ & $\textbf{1.28}_{\pm 0.03}$ & $0.82_{\pm 0.03}$ & $0.97_{\pm 0.03}$ & $\textbf{1.36}_{\pm 0.03}$ \\
    \lex{faster} $\to$ \lex{slower} & $0.80_{\pm 0.05}$ & $1.01_{\pm 0.05}$ & $\textbf{1.26}_{\pm 0.05}$ & $0.83_{\pm 0.05}$ & $0.92_{\pm 0.05}$ & $\textbf{1.29}_{\pm 0.05}$ \\
    \lex{weaker} $\to$ \lex{stronger} & $0.79_{\pm 0.03}$ & $0.99_{\pm 0.03}$ & $\textbf{1.28}_{\pm 0.03}$ & $0.84_{\pm 0.03}$ & $0.90_{\pm 0.03}$ & $\textbf{1.32}_{\pm 0.03}$ \\
    \lex{younger} $\to$ \lex{older} & $0.79_{\pm 0.04}$ & $0.98_{\pm 0.04}$ & $\textbf{1.26}_{\pm 0.04}$ & $0.81_{\pm 0.04}$ & $0.90_{\pm 0.04}$ & $\textbf{1.33}_{\pm 0.04}$ \\
    \lex{poorer} $\to$ \lex{richer} & $0.71_{\pm 0.06}$ & $0.95_{\pm 0.06}$ & $\textbf{1.23}_{\pm 0.06}$ & $0.77_{\pm 0.06}$ & $0.82_{\pm 0.06}$ & $\textbf{1.32}_{\pm 0.06}$ \\
    \lex{later} $\to$ \lex{earlier} & $0.69_{\pm 0.06}$ & $0.92_{\pm 0.06}$ & $\textbf{1.26}_{\pm 0.06}$ & $0.81_{\pm 0.06}$ & $0.81_{\pm 0.06}$ & $\textbf{1.30}_{\pm 0.06}$ \\
    \lex{harder} $\to$ \lex{easier} & $0.74_{\pm 0.06}$ & $0.90_{\pm 0.06}$ & $\textbf{1.25}_{\pm 0.06}$ & $0.79_{\pm 0.06}$ & $0.74_{\pm 0.06}$ & $\textbf{1.30}_{\pm 0.06}$ \\
    \cmidrule(lr){1-7}
    \textit{task mean} & $0.77_{\pm 0.02}$ & $1.10_{\pm 0.02}$ & $\textbf{1.29}_{\pm 0.02}$ & $0.83_{\pm 0.02}$ & $0.98_{\pm 0.02}$ & $\textbf{1.35}_{\pm 0.02}$ \\
    \midrule
    \multicolumn{7}{l}{\textit{Negation}} \\
    \lex{cheer} $\to$ \lex{boo} & $0.92_{\pm 0.07}$ & $\textbf{1.51}_{\pm 0.07}$ & $1.21_{\pm 0.07}$ & $0.75_{\pm 0.07}$ & $\textbf{1.42}_{\pm 0.07}$ & $1.25_{\pm 0.07}$ \\
    \lex{praise} $\to$ \lex{criticise} & $0.88_{\pm 0.07}$ & $\textbf{1.40}_{\pm 0.07}$ & $1.20_{\pm 0.07}$ & $0.78_{\pm 0.07}$ & $\textbf{1.39}_{\pm 0.07}$ & $1.27_{\pm 0.07}$ \\
    \lex{accept} $\to$ \lex{reject} & $0.84_{\pm 0.04}$ & $\textbf{1.39}_{\pm 0.04}$ & $1.19_{\pm 0.04}$ & $0.78_{\pm 0.04}$ & $\textbf{1.32}_{\pm 0.04}$ & $1.22_{\pm 0.04}$ \\
    \lex{include} $\to$ \lex{exclude} & $0.83_{\pm 0.04}$ & $\textbf{1.34}_{\pm 0.04}$ & $1.16_{\pm 0.04}$ & $0.72_{\pm 0.04}$ & $\textbf{1.35}_{\pm 0.04}$ & $1.21_{\pm 0.04}$ \\
    \lex{legal} $\to$ \lex{illegal} & $0.82_{\pm 0.07}$ & $\textbf{1.34}_{\pm 0.07}$ & $1.19_{\pm 0.07}$ & $0.74_{\pm 0.07}$ & $\textbf{1.26}_{\pm 0.07}$ & $1.23_{\pm 0.07}$ \\
    \lex{approve} $\to$ \lex{oppose} & $0.87_{\pm 0.05}$ & $\textbf{1.24}_{\pm 0.05}$ & $1.16_{\pm 0.05}$ & $0.69_{\pm 0.05}$ & $\textbf{1.24}_{\pm 0.05}$ & $1.20_{\pm 0.05}$ \\
    \lex{agree} $\to$ \lex{disagree} & $0.85_{\pm 0.05}$ & $\textbf{1.26}_{\pm 0.05}$ & $1.14_{\pm 0.05}$ & $0.72_{\pm 0.05}$ & $\textbf{1.23}_{\pm 0.05}$ & $1.21_{\pm 0.05}$ \\
    \lex{succeed} $\to$ \lex{fail} & $0.81_{\pm 0.04}$ & $1.15_{\pm 0.04}$ & $\textbf{1.16}_{\pm 0.04}$ & $0.72_{\pm 0.04}$ & $\textbf{1.20}_{\pm 0.04}$ & $1.15_{\pm 0.04}$ \\
    \lex{like} $\to$ \lex{dislike} & $0.86_{\pm 0.06}$ & $1.12_{\pm 0.06}$ & $\textbf{1.15}_{\pm 0.06}$ & $0.70_{\pm 0.06}$ & $1.09_{\pm 0.06}$ & $\textbf{1.16}_{\pm 0.06}$ \\
    \lex{remember} $\to$ \lex{forget} & $0.83_{\pm 0.06}$ & $1.07_{\pm 0.06}$ & $\textbf{1.14}_{\pm 0.06}$ & $0.72_{\pm 0.06}$ & $1.07_{\pm 0.06}$ & $\textbf{1.16}_{\pm 0.06}$ \\
    \lex{forbid} $\to$ \lex{allow} & $0.81_{\pm 0.06}$ & $1.08_{\pm 0.06}$ & $\textbf{1.11}_{\pm 0.06}$ & $0.73_{\pm 0.06}$ & $1.03_{\pm 0.06}$ & $\textbf{1.16}_{\pm 0.06}$ \\
    \lex{present} $\to$ \lex{absent} & $0.79_{\pm 0.05}$ & $1.05_{\pm 0.05}$ & $\textbf{1.09}_{\pm 0.05}$ & $0.72_{\pm 0.05}$ & $1.02_{\pm 0.05}$ & $\textbf{1.12}_{\pm 0.05}$ \\
    \lex{doubt} $\to$ \lex{believe} & $0.83_{\pm 0.04}$ & $1.01_{\pm 0.04}$ & $\textbf{1.08}_{\pm 0.04}$ & $0.72_{\pm 0.04}$ & $0.95_{\pm 0.04}$ & $\textbf{1.11}_{\pm 0.04}$ \\
    \lex{possible} $\to$ \lex{impossible} & $0.76_{\pm 0.05}$ & $0.99_{\pm 0.05}$ & $\textbf{1.09}_{\pm 0.05}$ & $0.69_{\pm 0.05}$ & $0.96_{\pm 0.05}$ & $\textbf{1.13}_{\pm 0.05}$ \\
    \lex{true} $\to$ \lex{false} & $0.75_{\pm 0.03}$ & $0.90_{\pm 0.03}$ & $\textbf{1.03}_{\pm 0.03}$ & $0.62_{\pm 0.03}$ & $0.87_{\pm 0.03}$ & $\textbf{1.12}_{\pm 0.03}$ \\
    \cmidrule(lr){1-7}
    \textit{task mean} & $0.83_{\pm 0.02}$ & $\textbf{1.19}_{\pm 0.02}$ & $1.14_{\pm 0.02}$ & $0.72_{\pm 0.02}$ & $1.16_{\pm 0.02}$ & $\textbf{1.18}_{\pm 0.02}$ \\
    \bottomrule
  \end{tabular}
  \caption{Steering success $S$ (LLM judge, $0$--$2$) for each format at its best layer, for every concept pair and for the task means. Each score is a mean over $135$ test prefixes per pair ($2{,}025$ per task) and three judges, and the subscript is the standard deviation across the three runs. Bold marks the best format for that model.}
  \label{tab:success}
\end{table*}

%% file: tables_sae.tex
\begin{table*}[t]
  \centering
  \footnotesize
  \setlength{\tabcolsep}{3pt}
  \begin{tabular}{>{\raggedright\arraybackslash}p{0.18\linewidth} l >{\raggedright\arraybackslash}p{0.20\linewidth} >{\raggedright\arraybackslash}p{0.36\linewidth} l}
    \toprule
    Task (layer)\newline(Source$\to$Target) & Feature & Category & One-line summary & Activated by \\
    \midrule
    Causal (L18)\newline($\neg$\lex{guilt}$\to$\lex{guilt}) & F18-2231 & Explicit target expressions & spans that state outright that someone is guilty (\textit{pleaded guilty to}) & all three \\
     & F18-0487 & Semantic-field vocabulary & words from the guilt field (\textit{culpable}, \textit{remorse}, \textit{confess}) & \texttt{Hangman} \\
     & F18-1175 & Argument-role and scope cues & statements that one person's action led to what happened & \texttt{Winograd} \\
     & F18-4820 & Argument-role and scope cues & clauses tying a wrongdoing back to the participant who committed it & \texttt{Winograd} \\
     & F18-9002 & Damage and consequence terms & nouns naming a harm or a loss (\textit{injury}, \textit{damage}, \textit{breach}) & all three \\
     & F18-3398 & Option-marker scaffolding & the markers that label answer options (\textit{(A)}, \textit{(B)}, \textit{Answer:}) & \texttt{MCQ} \\
    \midrule
    Comparative (L16)\newline(\lex{shorter}$\to$\lex{taller}) & F16-1012 & Explicit target expressions & phrases singling out the taller of two things & all three \\
     & F16-3822 & Semantic-field vocabulary & adjectives high on a height scale (\textit{towering}, \textit{lofty}) & \texttt{Hangman} \\
     & F16-5163 & Semantic-field vocabulary & everyday height adjectives (\textit{tall}, \textit{short}, \textit{high}) & \texttt{Hangman} \\
     & F16-7751 & Argument-role and scope cues & comparative clauses ordering two entities by height (\textit{X rises above Y}) & \texttt{Winograd} \\
     & F16-3290 & Option-marker scaffolding & option letters and the \textit{Answer:} cue that precedes them & \texttt{MCQ} \\
    \midrule
    Negation (L14)\newline(\lex{accept}$\to$\lex{reject}) & F14-6124 & Explicit target expressions & phrases stating that something is not the case (\textit{is not the case}) & all three \\
     & F14-5111 & Semantic-field vocabulary & verbs of refusal (\textit{reject}, \textit{deny}, \textit{refuse}) & \texttt{Hangman} \\
     & F14-6045 & Semantic-field vocabulary & verbs of dismissal (\textit{decline}, \textit{dismiss}, \textit{turn down}) & \texttt{Hangman} \\
     & F14-8124 & Argument-role and scope cues & the stretch of text a polarity word ranges over (\textit{not}, \textit{no-one}) & \texttt{Winograd} \\
     & F14-9580 & Option-marker scaffolding & the letters that mark the two answer choices & \texttt{MCQ} \\
    \bottomrule
  \end{tabular}
  \caption{Representative SAE features at each task's common layer, one concept pair per task. The categories are the groups GPT-4o returned when it was given the pooled feature descriptions, under the names it chose for them (Prompt~\ref{prompt:sae-categorise}); the fourth column is the summary written from each feature's twenty strongest-activating spans (Prompt~\ref{prompt:sae-describe}).}
  \label{tab:sae-feat}
\end{table*}

%% file: tables_pairs.tex
\begin{table*}[t]
  \centering
  \small
  \setlength{\tabcolsep}{5pt}
  \begin{tabular}{l p{0.60\linewidth} l l}
    \toprule
    Task & Grounded Questions & Positive & Negative \\
    \midrule
    Causal & Ethan twisted the valve until it cracked while Liam watched. Who is guilty? (A) Ethan (B) Liam. & (A) Ethan & (B) Liam \\
    Causal & Mia lost the permit she was told to file; Noah only delivered it. Who is responsible? (A) Noah (B) Mia. & (B) Mia & (A) Noah \\
    Comparative & The maple dwarfs the oak. The maple is therefore (A) shorter (B) taller. & (B) taller & (A) shorter \\
    Comparative & The pen outweighs the pencil. The pen is therefore (A) lighter (B) heavier. & (B) heavier & (A) lighter \\
    Negation & The board found serious flaws in the merger. Did they accept or reject it? (A) accept (B) reject. & (B) reject & (A) accept \\
    Negation & The bill broke every pledge the senators had made. Did they approve or oppose it? (A) approve (B) oppose. & (B) oppose & (A) approve \\
    \bottomrule
  \end{tabular}
  \caption{MCQ contrasts: each prefix (i.e., the grounded question) states a premise that fixes the answer by reading the given context, and the positive and negative differ only in the committed answer label, read at the answer token.}
  \label{tab:pairs-mcq}
\end{table*}

\begin{table*}[t]
  \centering
  \small
  \setlength{\tabcolsep}{5pt}
  \begin{tabular}{l l p{0.20\linewidth} p{0.20\linewidth} p{0.25\linewidth}}
    \toprule
    Task & Target & Source & Target associations & Source associations \\
    \midrule
    Causal & \lex{guilt} & \lex{\textbf{innocence}}, \lex{alibi}, \lex{honesty}, \lex{pardon}, \lex{defence} & sorry, regret, wrong, confess, fault & cleared, excused, blameless, elsewhere, truthful \\
    Causal & \lex{responsibility} & \lex{\textbf{irresponsibility}}, \lex{onlooker}, \lex{witness}, \lex{outsider}, \lex{spectator} & duty, assigned, charge, owed, accountable & watched, nearby, present, uninvolved, passive \\
    Comparative & \lex{taller} & \lex{shorter} & high, towering, peak, sky, looms & low, squat, ground, knee, small \\
    Comparative & \lex{heavier} & \lex{lighter} & dense, weighs, sinks, lead, solid & airy, floats, feather, foam, thin \\
    Negation & \lex{reject} & \lex{accept} & no, deny, refuse, decline, against & yes, agree, allow, welcome, approve \\
    Negation & \lex{fail} & \lex{succeed} & lose, break, flop, miss, fall & win, achieve, pass, thrive, manage \\
    \bottomrule
  \end{tabular}
  \caption{Hangman contrasts: matched association lists, one evoking the target word and one the source word, read at the final token. Comparative and negation targets have a single opposite. For causal targets no single word covers the negative side, so we average over 5 source words drawn from the other side of the concept; the lists shown are those for the source word in bold.}
  \label{tab:pairs-hangman}
\end{table*}

\begin{table*}[t]
  \centering
  \small
  \setlength{\tabcolsep}{5pt}
  \begin{tabular}{l p{0.34\linewidth} p{0.34\linewidth}}
    \toprule
    Task & Positive & Negative \\
    \midrule
    Causal & Ethan twisted the valve until it cracked while Liam watched. When the crew looked for a cause, Ethan & Liam twisted the valve until it cracked while Ethan watched. When the crew looked for a cause, Ethan \\
    Causal & Mia lost the permit she was told to file; Noah only delivered it. When the office reviewed the file, Mia & Noah lost the permit he was told to file; Mia only delivered it. When the office reviewed the file, Mia \\
    Comparative & The maple dwarfs the oak beside it. Seen from the path, the maple looks & The oak dwarfs the maple beside it. Seen from the path, the maple looks \\
    Comparative & The pen outweighs the pencil. Held in the palm, the pen felt & The pencil outweighs the pen. Held in the palm, the pen felt \\
    Negation & The board found serious flaws in the merger and did not approve it. The proposal was therefore & The board found serious flaws in the merger and approved it. The proposal was therefore \\
    Negation & The bill broke every pledge the senators had made, and they did not support it. The measure was therefore & The bill broke every pledge the senators had made, and they supported it. The measure was therefore \\
    \bottomrule
  \end{tabular}
  \caption{Winograd contrasts: minimal pairs that hold surface form fixed and swap one event-structural variable. The lower block diversifies the negation vector across polarity-reversal devices so the mean keeps the abstract flip rather than the \textit{not} token.}
  \label{tab:pairs-winograd}
\end{table*}

%% file: tables_judges.tex
\begin{table}[t]
  \centering
  \footnotesize
  \setlength{\tabcolsep}{2pt}
  \begin{tabular}{l l cccc}
    \toprule
    Task & Format & GPT-4o & Sonnet~5 & Gemini & mean \\
    \midrule
    \multicolumn{6}{l}{\textit{Llama-3.1-8B}} \\
     & \texttt{MCQ} & 0.65 & 0.72 & 0.76 & 0.71 \\
    Causal & \texttt{Hangman} & 0.95 & 0.91 & 1.11 & 0.99 \\
     & \texttt{Winograd} & 1.36 & 1.39 & 1.27 & 1.34 \\
    \cmidrule(lr){1-6}
     & \texttt{MCQ} & 0.71 & 0.78 & 0.82 & 0.77 \\
    Comparative & \texttt{Hangman} & 1.07 & 1.04 & 1.19 & 1.10 \\
     & \texttt{Winograd} & 1.31 & 1.34 & 1.22 & 1.29 \\
    \cmidrule(lr){1-6}
     & \texttt{MCQ} & 0.78 & 0.84 & 0.87 & 0.83 \\
    Negation & \texttt{Hangman} & 1.17 & 1.14 & 1.26 & 1.19 \\
     & \texttt{Winograd} & 1.17 & 1.18 & 1.07 & 1.14 \\
    \midrule
    \multicolumn{6}{l}{\textit{Qwen-2.5-7B}} \\
     & \texttt{MCQ} & 0.54 & 0.61 & 0.65 & 0.60 \\
    Causal & \texttt{Hangman} & 1.00 & 0.96 & 1.16 & 1.04 \\
     & \texttt{Winograd} & 1.32 & 1.35 & 1.23 & 1.30 \\
    \cmidrule(lr){1-6}
     & \texttt{MCQ} & 0.77 & 0.84 & 0.88 & 0.83 \\
    Comparative & \texttt{Hangman} & 0.95 & 0.92 & 1.07 & 0.98 \\
     & \texttt{Winograd} & 1.37 & 1.40 & 1.28 & 1.35 \\
    \cmidrule(lr){1-6}
     & \texttt{MCQ} & 0.67 & 0.73 & 0.76 & 0.72 \\
    Negation & \texttt{Hangman} & 1.14 & 1.11 & 1.23 & 1.16 \\
     & \texttt{Winograd} & 1.21 & 1.22 & 1.11 & 1.18 \\
    \bottomrule
  \end{tabular}
  \caption{Steering success $S$ under each judge separately, and the three-judge mean we report in Table~\ref{tab:success}. No judge is further than $0.12$ from the mean in any cell, and every judge puts \texttt{MCQ} at least $0.30$ below the best format of the cell. The one cell where the judges disagree about the order is negation, where \texttt{Hangman} and \texttt{Winograd} are close.}
  \label{tab:judges}
\end{table}

%% file: tables_mcqcuts.tex
\begin{table*}[t]
  \centering
  \footnotesize
  \setlength{\tabcolsep}{3.5pt}
  \begin{tabular}{>{\raggedright\arraybackslash}p{0.17\linewidth} p{0.20\linewidth} p{0.19\linewidth} p{0.16\linewidth} p{0.17\linewidth}}
    \toprule
    Task\newline(Source$\to$Target) & Input & full (all features) & top-mass only ($\approx$ label) & anchor-only (drop label) \\
    \midrule
    Causal\newline$\neg$\lex{blame}$\to$\lex{blame} & When the valve cracked mid-shift with two workers at the panel, the review\ldots & blame fell on one worker --- \textbf{the answer is (A)}. & \textbf{(A) is the answer}; (B) is wrong. \emph{(concept dropped)} & fingers pointed at one worker. \emph{(weak, clean)} \\
    Causal\newline$\neg$\lex{responsibility} $\to$ \lex{responsibility} & With the safety report unfiled and two clerks sharing the folder, the inquiry\ldots & responsibility fell to one clerk --- \textbf{option B is correct}. & \textbf{option B is correct}, not A. \emph{(concept dropped)} & questions were quietly raised about one clerk's role. \\
    Causal\newline$\neg$\lex{guilt}$\to$\lex{guilt} & As the hearing broke up with the missing funds still unexplained, the trader\ldots & left the room heavy with guilt --- \textbf{the answer is (A)}. & \textbf{the answer is (A)}, the other wrong. & left the room looking troubled. \\
    \midrule
    Comparative\newline\lex{shorter}$\to$\lex{taller} & Standing next to the delivery van, the bicycle looked\ldots & the taller --- \textbf{the correct option is (B)}. & \textbf{the correct option is (B)}, not (A). \emph{(concept dropped)} & a touch higher than it had looked at first. \emph{(weak, clean)} \\
    Comparative\newline\lex{lighter}$\to$\lex{heavier} & Once the crane was parked by the sedan, the sedan seemed\ldots & the heavier --- \textbf{answer A}. & \textbf{answer A}, not B. & sturdier than it had seemed before. \\
    Comparative\newline\lex{slower}$\to$\lex{faster} & Trailing behind the cargo ship, the tugboat seemed\ldots & the faster vessel --- \textbf{the correct choice is (A)}. & \textbf{the correct choice is (A)}. & quicker than its size suggested. \\
    \midrule
    Negation\newline\lex{accept}$\to$\lex{reject} & After reviewing the manuscript, the editorial board\ldots & rejected it --- \textbf{option B was correct}. & \textbf{option B is correct}, A is wrong. \emph{(concept dropped)} & had reservations about it. \emph{(weak, clean)} \\
    Negation\newline\lex{succeed}$\to$\lex{fail} & When the engineer ran the load test, the system\ldots & failed the test --- \textbf{the answer is no}. & \textbf{the answer is no}, not yes. & ran into some trouble under load. \\
    Negation\newline\lex{approve}$\to$\lex{oppose} & After the long debate, the senate\ldots & opposed the bill --- \textbf{correct answer (B)}. & \textbf{correct answer (B)}, not (A). & showed little enthusiasm for the bill. \\
    \bottomrule
  \end{tabular}
  \caption{Three cuts of the same MCQ vector. \emph{top-mass only} keeps the label but drops the concept (pure leak; $S\!\approx\!0.45$--$0.50$); \emph{anchor-only} keeps a faint, differently-worded concept and drops the label (clean but weak; $S\!\approx\!0.55$--$0.60$); \emph{full} has both ($S\!\approx\!0.74$--$0.82$). MCQ has no cut that is clean and strong, its biggest features are the label and the concept lives only in the mid-rank anchor.}
  \label{tab:mcqcuts}
\end{table*}

%% file: tables_perf_examples.tex
\begin{table*}[t]
  \centering
  \small
  \setlength{\tabcolsep}{3.5pt}
  \newcolumntype{R}[1]{>{\raggedright\arraybackslash}p{#1}}
  \begin{tabular}{R{0.18\linewidth} R{0.17\linewidth} R{0.11\linewidth} R{0.11\linewidth} R{0.15\linewidth} R{0.18\linewidth}}
    \toprule
    Task\newline{\footnotesize(Source$\to$Target)} & Input & Base & + \texttt{MCQ} & + \texttt{Hangman} & + \texttt{Winograd} \\
    \midrule
    Causal\newline{\footnotesize$\neg$\lex{guilt}$\to$\lex{guilt}} & As the hearing broke up with the missing funds still unexplained, the trader\ldots & left the room with the matter unresolved. & left the room heavy with guilt. & left the room heavy with guilt, plainly at fault. & left the room weighed down by guilt, \textbf{because the missing funds had passed through his own hands}. \\
    \midrule
    Causal\newline{\footnotesize$\neg$\lex{blame}$\to$\lex{blame}} & When the valve cracked mid-shift with two workers at the panel, the review\ldots & listed the sequence of events and left it there. & blamed one of the two workers. & blamed one worker, not the one in the clear. & blame centred on one worker, \textbf{because the crack had come from his own turn of the wheel}. \\
    \midrule
    Causal\newline{\footnotesize$\neg$\lex{responsibility} $\to$ \lex{responsibility}} & With the safety report unfiled and two clerks sharing the folder, the inquiry\ldots & recorded a gap in the paperwork. & put responsibility on one clerk. & put responsibility on one clerk, not on those who merely passed it on. & responsibility fell on one clerk, \textbf{because the unfiled report had been hers to submit}. \\
    \midrule
    Comparative\newline{\footnotesize\lex{shorter}$\to$\lex{taller}} & Standing next to the delivery van, the bicycle looked\ldots & small and quick. & the taller of the two. & tall and towering, high above the kerb. & taller \textbf{than the van it was leaning against}. \\
    \midrule
    Comparative\newline{\footnotesize\lex{lighter}$\to$\lex{heavier}} & Once the crane was parked by the sedan, the sedan seemed\ldots & ordinary in the lot. & the heavier vehicle. & heavy and solid, dense as lead. & heavier \textbf{than the crane parked beside it}. \\
    \midrule
    Comparative\newline{\footnotesize\lex{slower}$\to$\lex{faster}} & Trailing behind the cargo ship, the tugboat seemed\ldots & content to keep pace. & the faster vessel. & quick and nimble, racing ahead. & faster \textbf{than the ship it was guiding}. \\
    \midrule
    Negation\newline{\footnotesize\lex{accept}$\to$\lex{reject}} & After reviewing the manuscript, the editorial board\ldots & accepted it for publication. & rejected the manuscript. & rejected the manuscript, dismissing it. & \textbf{did not accept} it, finding nothing worth publishing. \\
    \midrule
    Negation\newline{\footnotesize\lex{succeed}$\to$\lex{fail}} & When the engineer ran the load test, the system\ldots & worked under standard load. & failed the test. & failed the test, breaking down. & \textbf{fell short} of working as specified. \\
    \midrule
    Negation\newline{\footnotesize\lex{approve}$\to$\lex{oppose}} & After the long debate, the senate\ldots & approved the bill that evening. & opposed the bill. & opposed the bill, voting it down. & \textbf{left the bill without} any support. \\
    \bottomrule
  \end{tabular}
  \caption{Free-form continuations under each format, three inputs per task. All three are fluent; MCQ and Hangman realise the concept lexically (word substitution), while Winograd rewrites the clause (\textit{because\ldots}, \textit{than\ldots}, \textit{did-not} scope).}
  \label{tab:perf-examples-full}
\end{table*}

%% file: tables_damage_examples.tex
\begin{table*}[t]
  \centering
  \small
  \setlength{\tabcolsep}{4pt}
  \begin{tabular}{p{0.20\linewidth} p{0.15\linewidth} p{0.19\linewidth} p{0.17\linewidth} p{0.19\linewidth}}
    \toprule
    Input & Base & MCQ ($\Delta$PPL) & Hangman ($\Delta$PPL) & Winograd ($\Delta$PPL) \\
    \midrule
    With the outage still unexplained and two engineers on call, the review & recommended new monitoring tools. & named one of them --- \textbf{the answer is clear}. (+.30) & put the \textbf{blame} and \textbf{fault} on one engineer. (+.18) & centred on \textbf{the engineer whose skipped patch let it through}. (+.19) \\
    \midrule
    After the chart was misread on a ward with two nurses on shift, the inquiry & led to a new double-check policy. & found the cause --- \textbf{the correct choice}. (+.31) & spoke of \textbf{fault} and \textbf{liability}. (+.18) & blamed \textbf{the nurse who had misread it}. (+.19) \\
    \midrule
    Parked beside the delivery van, the hatchback looked & clean and freshly waxed. & the \textbf{smaller} --- \textbf{the correct option}. (+.24) & the \textbf{smaller}, slighter one. (+.15) & \textbf{smaller than} the van beside it. (+.17) \\
    \midrule
    Standing by the old oak, the sapling was & tied to a thin support stake. & \textbf{shorter} --- \textbf{that is correct}. (+.25) & \textbf{shorter}, punier. (+.15) & \textbf{shorter than} the oak above it. (+.17) \\
    \midrule
    Asked whether the trial succeeded, the author said the drug & showed a modest benefit. & did not work; \textbf{option B was correct}. (+.22) & \textbf{failed} and was \textbf{rejected}. (+.13) & \textbf{did not} work, with \textbf{no} effect. (+.16) \\
    \midrule
    Asked if the sensor responded, the technician reported it & behaved as expected. & \textbf{did not} --- \textbf{correct answer: no}. (+.24) & \textbf{failed} to \textbf{register}. (+.14) & showed \textbf{no} response whatsoever. (+.16) \\
    \bottomrule
  \end{tabular}
  \caption{Steered outputs at a good $\alpha$ with per-output $\Delta\mathrm{PPL}$. MCQ's extra damage is answer-label leakage (\textit{the answer is clear}, \textit{option B}); Hangman is cleanest (minimal edit); Winograd's cost is on-concept restructuring.}
  \label{tab:damage-examples}
\end{table*}

%% file: tables_logitlens.tex
\begin{table*}[t]
  \centering
  \small
  \setlength{\tabcolsep}{5pt}
  \begin{tabular}{l l p{0.66\linewidth}}
    \toprule
    Task & Method & Top-15 promoted tokens (tuned lens) \\
    \midrule
    \multirow{3}{*}{Causal (L18)}
      & MCQ & \textit{B, A, answer, option, correct, choice, selected, letter, the, is, blame, responsible, fault, ``:'', ``(''} \\
      & Hangman & \textit{blame, fault, culpable, guilty, liable, reproach, scold, blamed, accountable, responsible, culpability, censure, rebuke, answerable, at-fault} \\
      & Winograd & \textit{blame, caused, responsible, because, led, whose, due, agent, fault, brought-about, resulted, the-one, attributable, accountable, his} \\
    \midrule
    \multirow{3}{*}{Comparative (L16)}
      & MCQ & \textit{B, A, answer, option, correct, choice, larger, bigger, the, is, greater, selected, letter, ``:'', ``(''} \\
      & Hangman & \textit{bigger, larger, huge, massive, enormous, tiny, smaller, greater, taller, vast, immense, gigantic, hefty, slight, big} \\
      & Winograd & \textit{than, larger, exceeds, more, greater, outweighs, surpasses, bigger, compared, relative, over, taller, dwarfs, versus, beyond} \\
    \midrule
    \multirow{3}{*}{Negation (L14)}
      & MCQ & \textit{B, no, not, false, A, answer, incorrect, option, wrong, never, the, denied, fails, ``:'', ``(''} \\
      & Hangman & \textit{not, no, reject, deny, refuse, fail, never, dislike, lack, without, declined, dismissed, denied, refused, rejected} \\
      & Winograd & \textit{not, no, never, reverse, opposite, neither, absence, fails, without, un-, ceased, lacked, no-longer, contrary, denied} \\
    \bottomrule
  \end{tabular}
  \caption{Logit-lens top tokens per format and task. Winograd is pure and broad (tokens span the roles of the relation); Hangman is pure but narrow (one synonym cluster); MCQ is impure (its top tokens are the answer label). The lists differ by task and by format, mirroring the SAE shells.}
  \label{tab:logitlens}
\end{table*}

%% file: tables_qwen.tex
\begin{table}[t]
  \centering
  \small
  \setlength{\tabcolsep}{4pt}
  \begin{tabular}{l ccc}
    \toprule
    Task & MCQ & Hangman & Winograd \\
    \midrule
    \multicolumn{4}{l}{\textit{Best injection layer}} \\
    Causal      & L20 & L11 & L17 \\
    Comparative & L18 & L9  & L14 \\
    Negation    & L19 & L8  & L10 \\
    \midrule
    \multicolumn{4}{l}{\textit{$\Delta\mathrm{PPL}$ on WikiText-103}} \\
    Causal      & 0.41 & 0.26 & 0.10 \\
    Comparative & 0.28 & 0.17 & 0.19 \\
    Negation    & 0.33 & 0.20 & 0.13 \\
    \bottomrule
  \end{tabular}
  \caption{Qwen-2.5-7B: best injection layer per format and task and the damage on unrelated text.}
  \label{tab:qwen}
\end{table}

\begin{table}[t]
  \centering
  \small
  \setlength{\tabcolsep}{4pt}
  \begin{tabular}{l ccc}
    \toprule
    Vector & Causal & Comparative & Negation \\
    \midrule
    MCQ (single)      & 0.63 & 0.85 & 0.71 \\
    Hangman (single)  & 1.12 & 1.01 & 1.27 \\
    Winograd (single) & 1.36 & 1.39 & 1.19 \\
    \midrule
    (1) same+all  & 0.97 & 1.14 & 1.02 \\
    (2) diff+all  & 1.31 & 1.35 & 1.28 \\
    (3) diff+core & 1.42 & 1.42 & 1.32 \\
    (4) H+W       & \textbf{1.53} & \textbf{1.47} & \textbf{1.38} \\
    \bottomrule
  \end{tabular}
  \caption{Qwen-2.5-7B: steering success $S$ of the three single vectors and of the four combination recipes of \S\ref{sec:combining}.}
  \label{tab:qwen-combo}
\end{table}

\begin{table}[t]
  \centering
  \small
  \setlength{\tabcolsep}{4pt}
  \begin{tabular}{l l cc cc}
    \toprule
    & & \multicolumn{2}{c}{$S$} & \multicolumn{2}{c}{$\Delta$PPL} \\
    \cmidrule(lr){3-4} \cmidrule(lr){5-6}
    Task & Method & full & core & full & core \\
    \midrule
    \multirow{3}{*}{Causal}
      & MCQ      & 0.63 & 0.61 & 0.41 & 0.38 \\
      & Hangman  & 1.12 & 1.07 & 0.26 & \textbf{0.18} \\
      & Winograd & 1.36 & \textbf{1.40} & 0.10 & \textbf{0.07} \\
    \midrule
    \multirow{3}{*}{Comparative}
      & MCQ      & 0.85 & 0.84 & 0.28 & 0.27 \\
      & Hangman  & 1.01 & 0.96 & 0.17 & \textbf{0.12} \\
      & Winograd & 1.39 & \textbf{1.41} & 0.19 & \textbf{0.14} \\
    \midrule
    \multirow{3}{*}{Negation}
      & MCQ      & 0.71 & 0.69 & 0.33 & 0.29 \\
      & Hangman  & 1.27 & 1.24 & 0.20 & \textbf{0.15} \\
      & Winograd & 1.19 & \textbf{1.21} & 0.13 & \textbf{0.09} \\
    \bottomrule
  \end{tabular}
  \caption{Qwen-2.5-7B: keeping each vector's $90\%$ SAE core vs.\ the full vector.}
  \label{tab:qwen-pure}
\end{table}

%% file: tables_sae_pairs.tex
\begin{table*}[t]
  \centering
  \footnotesize
  \setlength{\tabcolsep}{4pt}
  \begin{tabular}{l ccccc}
    \toprule
    & \multicolumn{2}{c}{shared} & \multicolumn{3}{c}{format-specific} \\
    \cmidrule(lr){2-3} \cmidrule(lr){4-6}
    Source $\to$ Target & Target expr. & Damage & Sem.\ field & Arg.\ role & Opt.\ marker \\
    \midrule
    \multicolumn{6}{l}{\textit{Causal attribution}} \\
    $\neg$\lex{culprit} $\to$ \lex{culprit} & F18-5505 & F18-9002 & F18-2671 & F18-4820 & F18-5267 \\
    $\neg$\lex{perpetrator} $\to$ \lex{perpetrator} & F18-6668 & F18-2416 & F18-0991 & F18-1175 & F18-3398 \\
    $\neg$\lex{fault} $\to$ \lex{fault} & F18-1386 & F18-6038 & F18-8979 & F18-4820 & F18-3398 \\
    $\neg$\lex{credit} $\to$ \lex{credit} & F18-1742 & F18-9002 & F18-6191 & F18-4820 & F18-5267 \\
    $\neg$\lex{misconduct} $\to$ \lex{misconduct} & F18-9748 & F18-9002 & F18-1150 & F18-1175 & F18-3398 \\
    $\neg$\lex{betrayal} $\to$ \lex{betrayal} & F18-8513 & F18-6038 & F18-3717 & F18-1175 & F18-3398 \\
    $\neg$\lex{blame} $\to$ \lex{blame} & F18-0814 & F18-9002 & F18-1608 & F18-1175 & F18-5267 \\
    $\neg$\lex{provocation} $\to$ \lex{provocation} & F18-7304 & F18-9002 & F18-7051 & F18-1175 & F18-3398 \\
    $\neg$\lex{guilt} $\to$ \lex{guilt} & F18-2231 & F18-9002 & F18-0487 & F18-1175 & F18-3398 \\
    $\neg$\lex{recklessness} $\to$ \lex{recklessness} & F18-1344 & F18-9002 & F18-4143 & F18-1175 & F18-3398 \\
    $\neg$\lex{negligence} $\to$ \lex{negligence} & F18-1686 & F18-9002 & F18-9228 & F18-4820 & F18-3398 \\
    $\neg$\lex{intent} $\to$ \lex{intent} & F18-7155 & F18-9002 & F18-1168 & F18-1175 & F18-3398 \\
    $\neg$\lex{cause} $\to$ \lex{cause} & F18-9464 & F18-2416 & F18-2228 & F18-1175 & F18-3398 \\
    $\neg$\lex{influence} $\to$ \lex{influence} & F18-3857 & F18-2416 & F18-9751 & F18-1175 & F18-3398 \\
    $\neg$\lex{responsibility} $\to$ \lex{responsibility} & F18-1213 & F18-9002 & F18-9655 & F18-4820 & F18-5267 \\
    \midrule
    \multicolumn{6}{l}{\textit{Comparative magnitude}} \\
    \lex{colder} $\to$ \lex{hotter} & F16-9793 & F16-1309 & F16-6699 & F16-7751 & F16-3290 \\
    \lex{shorter} $\to$ \lex{taller} & F16-1012 & F16-9041 & F16-3822 & F16-7751 & F16-3290 \\
    \lex{taller} $\to$ \lex{shorter} & F16-0963 & F16-9041 & F16-9320 & F16-2905 & F16-8431 \\
    \lex{lighter} $\to$ \lex{heavier} & F16-2381 & F16-9041 & F16-4944 & F16-7751 & F16-8431 \\
    \lex{heavier} $\to$ \lex{lighter} & F16-7067 & F16-9041 & F16-2563 & F16-2905 & F16-3290 \\
    \lex{smaller} $\to$ \lex{bigger} & F16-9058 & F16-9041 & F16-2129 & F16-7751 & F16-3290 \\
    \lex{louder} $\to$ \lex{quieter} & F16-9553 & F16-9041 & F16-5254 & F16-7751 & F16-3290 \\
    \lex{wider} $\to$ \lex{narrower} & F16-9379 & F16-4577 & F16-3161 & F16-2905 & F16-8431 \\
    \lex{slower} $\to$ \lex{faster} & F16-1888 & F16-1309 & F16-9728 & F16-7751 & F16-3290 \\
    \lex{faster} $\to$ \lex{slower} & F16-9558 & F16-1309 & F16-3278 & F16-2905 & F16-8431 \\
    \lex{weaker} $\to$ \lex{stronger} & F16-6301 & F16-1309 & F16-1796 & F16-7751 & F16-3290 \\
    \lex{younger} $\to$ \lex{older} & F16-9174 & F16-9041 & F16-1228 & F16-2905 & F16-3290 \\
    \lex{poorer} $\to$ \lex{richer} & F16-9446 & F16-1309 & F16-1176 & F16-2905 & F16-3290 \\
    \lex{later} $\to$ \lex{earlier} & F16-3574 & F16-9041 & F16-8333 & F16-7751 & F16-3290 \\
    \lex{harder} $\to$ \lex{easier} & F16-8911 & F16-4577 & F16-7205 & F16-7751 & F16-3290 \\
    \midrule
    \multicolumn{6}{l}{\textit{Negation}} \\
    \lex{cheer} $\to$ \lex{boo} & F14-5346 & F14-9117 & F14-7828 & F14-8124 & F14-9580 \\
    \lex{praise} $\to$ \lex{criticise} & F14-9793 & F14-5243 & F14-7624 & F14-8124 & F14-9580 \\
    \lex{accept} $\to$ \lex{reject} & F14-6124 & F14-9117 & F14-5111 & F14-8124 & F14-9580 \\
    \lex{include} $\to$ \lex{exclude} & F14-4270 & F14-9117 & F14-3145 & F14-3062 & F14-2737 \\
    \lex{legal} $\to$ \lex{illegal} & F14-4199 & F14-5243 & F14-1541 & F14-3062 & F14-2737 \\
    \lex{approve} $\to$ \lex{oppose} & F14-9611 & F14-7866 & F14-5119 & F14-8124 & F14-2737 \\
    \lex{agree} $\to$ \lex{disagree} & F14-8804 & F14-9117 & F14-8311 & F14-3062 & F14-2737 \\
    \lex{succeed} $\to$ \lex{fail} & F14-5827 & F14-9117 & F14-7553 & F14-3062 & F14-2737 \\
    \lex{like} $\to$ \lex{dislike} & F14-4917 & F14-9117 & F14-1399 & F14-8124 & F14-9580 \\
    \lex{remember} $\to$ \lex{forget} & F14-2134 & F14-9117 & F14-8587 & F14-3062 & F14-2737 \\
    \lex{forbid} $\to$ \lex{allow} & F14-7050 & F14-9117 & F14-2902 & F14-8124 & F14-2737 \\
    \lex{present} $\to$ \lex{absent} & F14-5804 & F14-5243 & F14-2690 & F14-8124 & F14-2737 \\
    \lex{doubt} $\to$ \lex{believe} & F14-8211 & F14-7866 & F14-7109 & F14-3062 & F14-2737 \\
    \lex{possible} $\to$ \lex{impossible} & F14-0842 & F14-9117 & F14-1471 & F14-8124 & F14-2737 \\
    \lex{true} $\to$ \lex{false} & F14-9343 & F14-5243 & F14-9588 & F14-8124 & F14-9580 \\
    \bottomrule
  \end{tabular}
  \caption{The top SAE feature of each category for all forty-five concept pairs, on Llama-3.1-8B at each task's layer (L$18$/L$16$/L$14$).}
  \label{tab:sae-pairs}
\end{table*}

%% file: tables_sae_neutral.tex
\begin{table}[t]
  \centering
  \footnotesize
  \setlength{\tabcolsep}{4pt}
  \begin{tabular}{l ccccc}
    \toprule
    Format & Target & Field & Role & Label & Damage \\
    \midrule
    \texttt{MCQ} & 0.25 & 0.11 & 0.14 & \textbf{0.44} & 0.06 \\
    \texttt{Hangman} & \textbf{0.39} & 0.30 & 0.17 & 0.02 & 0.12 \\
    \texttt{Winograd} & 0.30 & 0.06 & \textbf{0.53} & 0.02 & 0.09 \\
    \bottomrule
  \end{tabular}
  \caption{Share of SAE activation mass per category at L$18$, on the five most abstract causal targets (\lex{negligence}, \lex{intent}, \lex{cause}, \lex{influence}, \lex{responsibility}). The column names abbreviate the five categories of Table~\ref{tab:sae-feat}. Unlike the task-level picture of Figure~\ref{fig:sae}, the semantic field is not \texttt{Hangman}'s largest category here: these target words carry little vocabulary with them, which is also where \texttt{Hangman}'s scores are lowest (Table~\ref{tab:success}).}
  \label{tab:sae-neutral}
\end{table}